\documentclass{article} % For LaTeX2e
\usepackage{iclr2027_conference,times}

\usepackage{amsmath,amsfonts,bm}

\def\eqref#1{equation~\ref{#1}}
\def\1{\bm{1}}

\def\vd{{\bm{d}}}

\def\vz{{\bm{z}}}

\DeclareMathAlphabet{\mathsfit}{\encodingdefault}{\sfdefault}{m}{sl}
\SetMathAlphabet{\mathsfit}{bold}{\encodingdefault}{\sfdefault}{bx}{n}

\usepackage{hyperref}
\usepackage{url}
\usepackage{booktabs}
\usepackage{graphicx}
\usepackage{array}
\usepackage{multirow}
\usepackage{wrapfig}
\usepackage{float}
\usepackage{enumitem}

\usepackage{xcolor}

\title{Decompose to Restore: Factor-Specific Adaptation for Image Restoration under Composite Degradations}

\author{Heyang Li$^{1}$, Wenlong Jiao$^{2}$,
Dongwei Ren$^{2}$\thanks{Corresponding author.},
Qinghua Hu$^{2}$, Pengfei Zhu$^{2,3,4,5}$ \\[3pt]
$^{1}$School of Cybersecurity, Tianjin University \\
$^{2}$School of Artificial Intelligence, Tianjin University \\
$^{3}$School of Automation, Southeast University \\
$^{4}$Low-Altitude Intelligence Laboratory, Xiong'an National Innovation Center \\
$^{5}$Hebei Key Laboratory of Low-Altitude Airspace Management and Embodied \\
\phantom{$^{5}$}Intelligent Technology and Equipment \\[3pt]
E-mail: \texttt{\{chlhy,wenlong,rendw,huqinghua,zhupengfei\}@tju.edu.cn}
}

\renewcommand{\headrulewidth}{0pt} %去掉页眉

\iclrfinalcopy % Uncomment for camera-ready version, but NOT for submission.
\begin{document}

\maketitle

\begin{abstract}
Image restoration under composite degradations requires a unified model to handle multiple degradation factors that often co-occur in real-world images. Existing all-in-one methods typically treat each degradation type as an independent restoration condition or use degradation cues only as implicit conditioning, which limits factor-specific restoration behavior under composite degradations. We observe that restoration models already encode degradation-factor information, but such information is not well organized for factor-wise adaptation. We propose DFLoRA, a unified restoration network that decomposes composite degradations into reusable factors with dedicated low-rank adaptations. DFLoRA explicitly organizes latent degradation information into reusable factor representations and composition coefficients, decomposes a composite degradation into its fundamental factors, and equips each factor with a dedicated low-rank restoration executor. The resulting factor-specific adaptations are then composed according to the inferred degradation composition, directly translating degradation composition into adaptation composition. On the composite degradation restoration benchmark, DFLoRA achieves a PSNR gain of 1.23 dB over the strongest competing method, and it also achieves state-of-the-art performance across multiple single-degradation tasks in the standard all-in-one restoration setting. Code is available at \url{https://github.com/mayerlee0202/DFLoRA}.
\end{abstract}
\section{Introduction}
\label{sec:intro}

\begin{figure}[t]
    \centering
    \includegraphics[width=\linewidth]{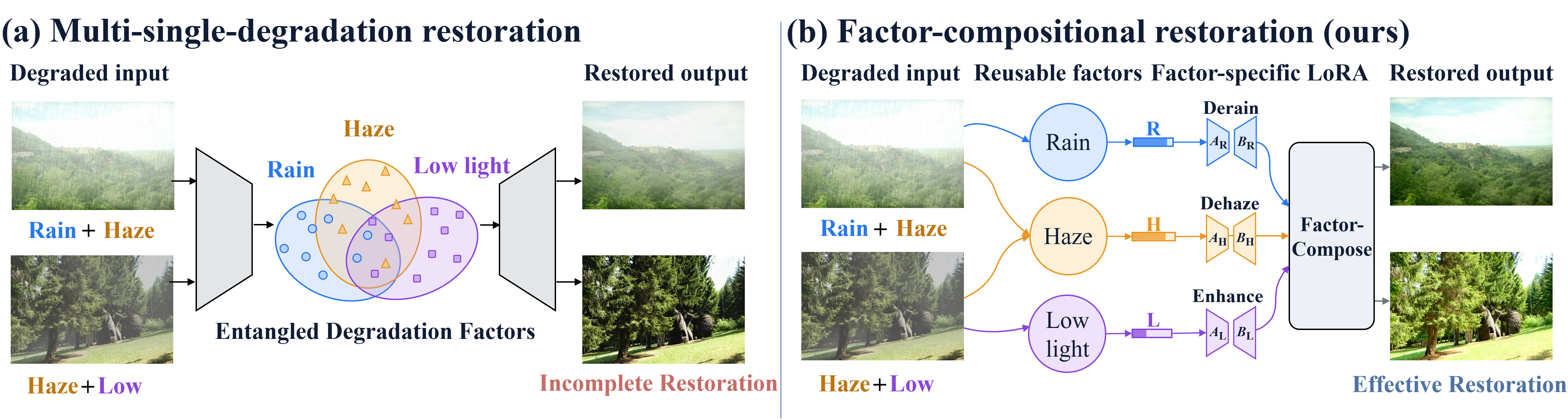}
    \caption{(a) Multi-single-degradation restoration with entangled degradation factors can leave residual degradations in composite inputs. (b) \textsc{DFLoRA} explicitly organizes reusable degradation factors and composes their corresponding low-rank adaptations for composite image restoration.}
    \label{fig:intro_comparison}
\end{figure}

Image restoration aims to recover a clean image from its degraded observation. Driven by large-scale synthetic data and increasingly powerful architectures, deep restoration models can now recover individual degradations such as rain, haze, snow, and low light with high fidelity~\citep{zamir2021multi,qiu2023mb,chen2021all,cai2023retinexformer,chen2022simple,wang2022deraining}. This progress has motivated \emph{all-in-one} restoration, where a single network is trained to handle multiple degradation types jointly~\citep{li2022all,potlapalli2023promptir,valanarasu2022transweather,li2026allinone}. In the prevailing paradigm, however, ``all-in-one'' largely follows a \emph{multi-single-degradation} setting, where training and evaluation are primarily organized around separate single-degradation tasks rather than explicitly modeling the composition of co-occurring degradation factors. Real-world images, in contrast, are rarely corrupted by a single factor. For example, night scenes may simultaneously suffer from low light and noise, while haze often co-occurs with rain or snow. Composite degradation cannot be fully characterized by independent single degradations because their effects can interact. For example, haze can obscure rain streaks, while low-light conditions can challenge the assumptions underlying conventional dehazing methods. As illustrated in Fig.~\ref{fig:intro_comparison}(a), multi-single-degradation restoration can leave residual degradations in composite inputs when the underlying factors remain entangled.

Recent benchmarks such as CDD-11~\citep{guo2024onerestore} have introduced composite degradation settings for evaluating all-in-one restoration models. Existing approaches ~\citep{zhu2025intelligent,mao2026allrestorer,lee2026mmfeir} demonstrate that a shared model can handle different combinations of degradations, extending all-in-one restoration beyond isolated degradation types. Yet, these combinations are typically handled as joint degradation conditions, without explicitly modeling the underlying factors and their composition. For example, haze and rain may co-occur in one composite, while low light and haze may form another, suggesting that the same degradation factor can recur across different composites. This motivates a more fundamental question: \emph{can composite degradations be explicitly decomposed into reusable fundamental factors, and can restoration adaptation be organized according to their composition?}

Interestingly, we find that existing all-in-one restoration models already encode substantial degradation-factor information, yet this information is not well organized for factor-specific adaptation. A linear probe on a backbone trained under a composite degradation setting achieves a mean per-factor AUC of $0.997$, indicating that degradation-factor information is already encoded and linearly recoverable (Appendix~\ref{app:representation}). However, an 11-way nearest-centroid classifier achieves only $67.9\%$ accuracy  (Table~\ref{tab:ablation_dfo}), revealing that the representation remains poorly organized at the factor level. These observations highlight a gap between degradation awareness and factor-specific restoration, with factor information encoded but not explicitly decomposed into reusable factors.

Building on this insight, we propose \textsc{DFLoRA}, a factor-compositional low-rank adaptation framework that transforms implicit degradation knowledge into an explicit factor structure and provides each factor with a dedicated restoration adaptation. As illustrated in Fig.~\ref{fig:intro_comparison}(b), we (i) explicitly organize latent degradation information using learnable factor prototypes and multi-label supervision, yielding factor-level representations and composition coefficients; (ii) decompose a composite degradation into its fundamental factors, e.g., low+haze+rain $\rightarrow$ {low, haze, rain}; (iii) equip each factor with a dedicated restoration executor implemented as a low-rank branch using the LoRA parameterization~\citep{hu2021lora}, establishing a direct correspondence between degradation factors and restoration adaptations; (iv) compose the factor-specific adaptations according to the inferred degradation composition, weighting each adaptation by its corresponding composition coefficient. Degradation composition is thereby directly translated into adaptation composition.

To summarize, our contributions are:
\begin{itemize}
\item We advance all-in-one restoration toward explicit modeling of composite degradations by identifying a gap between degradation awareness and factor-wise adaptation, motivating a compositional view based on reusable degradation factors.
\item We propose \textsc{DFLoRA}, which explicitly organizes latent degradation information, assigns each fundamental factor an independent factor-specific LoRA, and composes these adaptations according to the degradation composition of the input.
\item We comprehensively validate \textsc{DFLoRA} on CDD-11, achieving $32.01$ dB PSNR and a $1.23$ dB improvement over existing state-of-the-art methods, with consistent gains on composite degradations. We further achieve state-of-the-art performance under the multi-single-degradation all-in-one restoration setting, together with systematic analyses of factor representation, factor composition, and adaptation behavior.

\end{itemize}

\section{Related Work}
\label{sec:related}

\subsection{All-in-One Image Restoration}

All-in-one image restoration aims to unify multiple restoration tasks within a single model~\citep{zeng2025all,li2022all}. Early approaches focus on learning shared representations that accommodate different degradation types, while subsequent methods introduce degradation-aware feature modulation and conditional mechanisms to adapt a common restoration network to individual degradation conditions~\citep{yao2024neural,zhang2023ingredient,potlapalli2023promptir,hu2025universal,valanarasu2022transweather}. More recently, expert-based methods allocate specialized restoration capacity across different degradation conditions~\citep{zamfir2025complexity,wang2025moerl,lin2026unirestorer}, while diffusion-based approaches exploit pretrained generative priors for unified restoration~\citep{cheng2026unildiff,liu2026fape,jiang2024autodir,luo2025visual}. LoRA-based approaches equip models with degradation-specific restoration capabilities through low-rank adapters~\citep{ai2024lora,serrano2026adaptive,zhang2024uir}. Despite these architectural advances, the prevailing formulation remains largely \emph{multi-single-degradation}, where each degradation type is treated as an individual restoration condition with its corresponding restoration capability. This formulation has proven effective for handling diverse single degradations within one unified model, but it implicitly assumes a direct correspondence between a degradation condition and a restoration objective. When multiple degradation factors co-occur, this one-factor-to-one-restoration correspondence no longer directly holds, motivating explicit modeling of degradation composition.

\subsection{Composite Degradation Restoration}

Recent studies have increasingly investigated image restoration under composite degradations, where multiple degradation factors co-occur in a single image~\citep{jiang2025survey,wang2025dual,zhou2025unires}. Existing approaches can be broadly grouped into three directions. Unified composite restoration methods typically retain a shared restoration backbone while introducing degradation-aware conditions or adaptive mechanisms to specialize the restoration process for different combinations of degradations. OneRestore~\citep{guo2024onerestore} uses scene descriptors to condition the restoration network on the overall degradation scenario, including composite conditions. AllRestorer~\citep{mao2026allrestorer} models composite scene embeddings and further estimates adaptive weights for individual degradations to control their restoration intensity. CDIR~\citep{cui2026cdir} extracts degradation-related context priors from the input and iteratively updates them with intermediate restoration features to guide its dynamic operations. Prior-guided methods instead exploit additional degradation-related priors to complement the information available from the degraded input, with MMFE-IR~\citep{lee2026mmfeir} deriving such priors from a multimodal large language model. Agent-based methods~\citep{zhu2025intelligent,lu2026restore,chen2026rar} formulate composite restoration as a sequence of perception, reasoning, and restoration operations. Despite these different strategies, existing approaches primarily use degradation information to condition restoration, provide external guidance, or organize restoration procedures, rather than establishing an explicit correspondence between reusable degradation factors and dedicated restoration adaptations. In contrast, we model composite degradation at the factor level and directly translate degradation composition into the composition of factor-specific restoration adaptations.
\section{Method}
\label{sec:method}

\subsection{Overview}
\label{sec:method_overview}

Composite image restoration requires a unified model for multiple co-occurring degradation factors. Rather than treating each degradation combination as an independent restoration condition, we propose \textbf{D}egradation \textbf{F}actor-specific \textbf{LoRA} (\textsc{DFLoRA}), a unified restoration network that decomposes composite degradations into reusable factors and composes the corresponding factor-specific LoRA adaptations.

Given a degraded image $\mathbf{x}\in\mathbb{R}^{C_{\mathrm{in}}\times H\times W}$, \textsc{DFLoRA} processes the input through an encoder--decoder hierarchy and produces an intermediate bottleneck feature $\mathbf{F}_{\mathrm{mid}}$ together with multi-scale decoder features. We introduce two key components within this architecture. \textbf{Degradation Factor Organization (DFO)} decomposes the latent degradation information over $K$ reusable degradation factors and estimates non-exclusive decomposition coefficients
$\boldsymbol{\alpha}=[\alpha_1,\ldots,\alpha_K]^\top$.
\textbf{Factorized Restoration Adaptation (FRA)} translates
this factor composition into restoration adaptations.
It uses the bottleneck representation to provide
stage-conditioned restoration context and introduces
factor-specific LoRA residuals to specialize the shared K/V
projections for individual degradation factors, and composes their restoration
responses according to the estimated decomposition coefficients.

\begin{figure}[t]
    \centering
    \includegraphics[width=\linewidth]{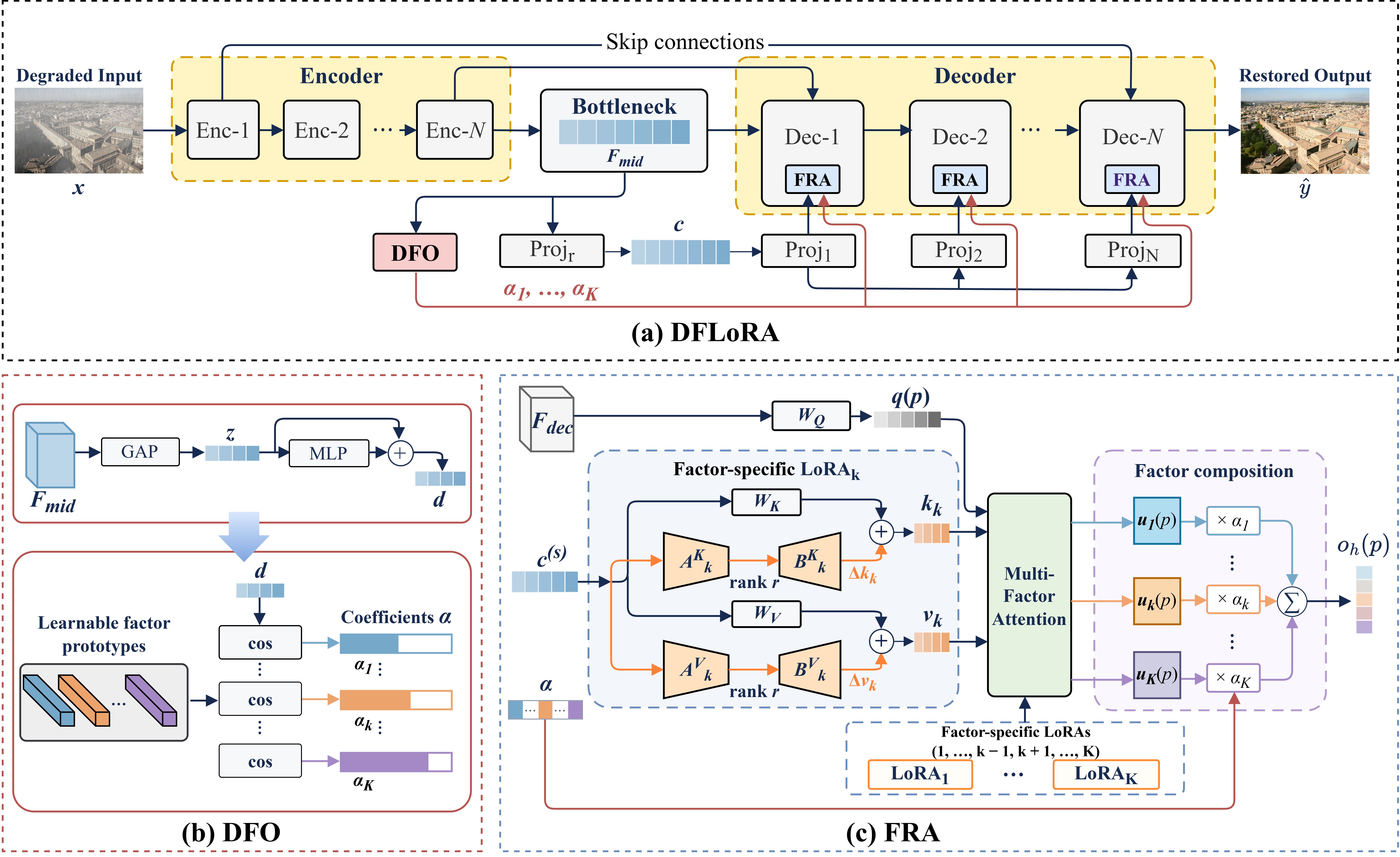}
    \caption{\textbf{Overview of \textsc{DFLoRA}.}
    (a) The overall architecture for image restoration under
composite degradations.
(b) Degradation Factor Organization (DFO) module uses learnable
factor prototypes to predict a coefficient for each degradation factor
from bottleneck features.
(c) Factorized Restoration Adaptation (FRA) assigns a
factor-specific LoRA to each degradation factor and combines the resulting
restoration responses using the coefficients predicted by DFO.}
    \label{fig:overview}
\end{figure}

DFO determines the constituent factors of the input degradation,
while FRA constructs and composes their restoration responses. Within FRA, decoder features spatially modulate the factor-specific
responses, which are then combined according to the estimated
decomposition coefficients. This design maps degradation
composition directly to adaptation composition, allowing each
factor-specific adaptation to be reused across different composite
conditions without requiring a separate restoration branch for
each degradation combination. Fig.~\ref{fig:overview} illustrates
the overall architecture.

\subsection{Degradation Factor Organization}
\label{sec:factorization}

We first organize the degradation information contained in the intermediate representation of \textsc{DFLoRA} into an explicit set of reusable constituent factors. Given the bottleneck feature $\mathbf{F}_{\mathrm{mid}}$, we apply global average pooling (GAP) to obtain a compact descriptor
\begin{equation}
    \mathbf{z}
    =
    \mathtt{GAP}\!\left(\mathbf{F}_{\mathrm{mid}}\right)
    \in\mathbb{R}^{d},
    \label{eq:z_gap}
\end{equation}
where $\mathtt{GAP}(\cdot)$ denotes global average pooling and $d$ is the dimensionality of the bottleneck representation.

The descriptor $\mathbf{z}$ already contains degradation-related information, but this information is not explicitly separated according to constituent degradation factors. We therefore introduce DFO to construct a factor-oriented representation while keeping its supervision decoupled from the main restoration pathway. Specifically, we apply DFO to a detached copy of $\mathbf{z}$:
\begin{equation}
    \mathbf{d}
    =
    \mathtt{sg}(\mathbf{z})
    +
    \mathtt{MLP}\!\left(
        \mathtt{LN}\!\left(
            \mathtt{sg}(\mathbf{z})
        \right)
    \right),
    \label{eq:deg_repr}
\end{equation}
where $\mathtt{sg}(\cdot)$ denotes the stop-gradient operation, $\mathtt{LN}(\cdot)$ denotes layer normalization, and $\mathtt{MLP}(\cdot)$ denotes a lightweight residual mapping whose output branch is initialized to zero. We isolate the gradients so that the restoration losses
optimize only the restoration branch, while the factor supervision loss is dedicated to learning factor decomposition. The residual mapping then provides a compact feature space in which the latent degradation information can be reorganized according to constituent factors.

We maintain $K$ learnable factor prototypes
$\{\mathbf{b}_k\}_{k=1}^{K}$,
where $\mathbf{b}_k\in\mathbb{R}^{d}$ represents the $k$-th degradation factor. For each factor, we measure the similarity between the organized degradation representation and its prototype using normalized cosine similarity:
\begin{equation}
    \ell_k
    =
    \tau
    \frac{
        \mathbf{d}^{\top}\mathbf{b}_k
    }{
        \|\mathbf{d}\|_2
        \|\mathbf{b}_k\|_2
    },
    \qquad
    \alpha_k
    =
    \sigma(\ell_k),
    \label{eq:factor_coeff}
\end{equation}
where $\tau>0$ is a learnable bounded logit scale and $\sigma(\cdot)$ denotes the sigmoid function.

We use independent sigmoid activations rather than a softmax classifier because multiple degradation factors may coexist in the same image. During training, we supervise the factor coefficients with a standard multi-label binary cross-entropy loss, denoted by $\mathcal{L}_{\mathrm{fac}}$, using the factor-presence labels of each training sample.

The resulting vector
$\boldsymbol{\alpha}=[\alpha_1,\ldots,\alpha_K]^\top$
serves as the decomposition coefficients of the input degradation over the learned factor vocabulary. A composite degradation is therefore represented by the joint activation of its constituent factors rather than by assigning the entire input to a single degradation-combination class. We use these coefficients to compose the corresponding restoration adaptations in the decoder.

\subsection{Factorized Restoration Adaptation}
\label{sec:adaptation}

Given the degradation decomposition from DFO, we introduce FRA to associate each constituent factor with a dedicated low-rank restoration adaptation and compose their responses according to the inferred degradation composition. This allows the decoder to construct restoration behavior from the same factor structure used to describe the input degradation.

For decoder stage $s\in\{1,\ldots,S\}$, we map the undetached bottleneck descriptor $\mathbf{z}$ to a stage-conditioned restoration context
\begin{equation}
    \mathbf{c}^{(s)}
    =
    \mathtt{LN}\!\left(
        \mathtt{Proj}_{s}\!\left(
            \mathtt{Proj}_{\mathrm{r}}(\mathbf{z})
        \right)
    \right),
    \label{eq:stage_restore}
\end{equation}
where $\mathtt{Proj}_{\mathrm{r}}(\cdot)$ denotes the restoration projection shared across decoder stages and $\mathtt{Proj}_{s}(\cdot)$ denotes the projection associated with decoder stage $s$. We share the restoration context across all degradation factors and introduce factor-specific specialization only through lightweight LoRA residuals.

For a decoder block, let $\mathbf{W}_{K}$ and $\mathbf{W}_{V}$ denote the key and value projection matrices shared across all degradation factors. Omitting the stage index for clarity, we define the key and value representations for factor $k$ as
\begin{equation}
    \mathbf{k}_k
    =
    \mathbf{W}_{K}\mathbf{c}
    +
    \frac{\gamma}{r}
    \mathbf{B}^{K}_{k}
    \mathbf{A}^{K}_{k}
    \mathbf{c},
    \qquad
    \mathbf{v}_k
    =
    \mathbf{W}_{V}\mathbf{c}
    +
    \frac{\gamma}{r}
    \mathbf{B}^{V}_{k}
    \mathbf{A}^{V}_{k}
    \mathbf{c},
    \label{eq:factor_kv}
\end{equation}
where $\mathbf{A}^{K}_{k}$ and $\mathbf{A}^{V}_{k}$ project the restoration context into a rank-$r$ latent space, while $\mathbf{B}^{K}_{k}$ and $\mathbf{B}^{V}_{k}$ project it back to the decoder feature dimension. The factor $\gamma/r$ controls the scale of the low-rank residual. The shared projections model restoration information common to different degradation factors, whereas the LoRA residuals introduce factor-specific deviations. We therefore obtain factor-specific restoration behavior with only lightweight low-rank parameters rather than separate restoration branches.

We further make each factor-specific adaptation responsive to the current decoder feature. Let $\mathbf{q}_h(p)$ denote the query vector at spatial position $p$ and attention head $h$, obtained from the decoder feature through the shared query projection $\mathbf{W}_{Q}$. For factor $k$, we compute its spatial response as
\begin{equation}
    g_{h,k}(p)
    =
    2\,\sigma\!\left(
        \frac{
            \mathbf{q}_h(p)^{\top}\mathbf{k}_{h,k}
        }{
            \sqrt{d_h}
        }
    \right),
    \qquad
    \mathbf{u}_{h,k}(p)
    =
    g_{h,k}(p)\mathbf{v}_{h,k},
    \label{eq:factor_gate}
\end{equation}
where $d_h$ denotes the attention-head dimension. The image-level decomposition coefficients specify which degradation factors should contribute to restoration, while $g_{h,k}(p)$ provides a spatially varying response for each factor within the decoder feature.

Let $a_k$ denote the factor coefficient used by the decoder. At inference time, $a_k=\alpha_k$, while training may use supervised or mixed coefficients as described in the experimental settings. We compose the factor-specific responses as
\begin{equation}
    Z_a=\max\!\left(1,\sum_{k=1}^{K}a_k\right),
    \qquad
    \mathbf{o}_h(p)=Z_a^{-1}\sum_{k=1}^{K}a_k\,\mathbf{u}_{h,k}(p).
    \label{eq:adaptation_composition}
\end{equation}

We project the composed response back to the decoder feature space and add it as a residual update. The normalization keeps the magnitude of the factor-specific update from increasing simply because more degradation factors are active. When the total factor activation is below one, the update remains proportionally attenuated rather than being renormalized to full strength. If no factor is active, the factor-specific branch contributes no additional update.

With this formulation, DFO provides the degradation composition and the decoder uses the same coefficients to combine the corresponding factor-specific LoRA responses. A factor-specific adaptation can therefore be reused across different composite conditions whenever the associated degradation factor is present.
\section{Experiments}
\label{sec:exp}

We evaluate \textsc{DFLoRA} under two complementary restoration settings.

\paragraph{Composite Degradation Restoration.}
Our main experiments are conducted on CDD-11~\citep{guo2024onerestore}, which contains 11 degradation conditions constructed from four constituent degradation factors: rain, haze, snow, and low light. The benchmark includes single-, double-, and triple-degradation cases, providing a controlled setting for evaluating degradation decomposition and composite restoration. We use the CDD-11 training set for optimization and evaluate on its corresponding test sets.

\paragraph{Multi-Single-Degradation Restoration.}
We further evaluate \textsc{DFLoRA} across five individual restoration tasks with distinct degradation types and datasets. Specifically, BSD400~\citep{arbelaez2010contour} and WED~\citep{ma2016waterloo} are used for denoising training, with BSD68~\citep{martin2001database} under Gaussian noise of $\sigma=25$ for evaluation; Rain100L~\citep{yang2019joint} is used for deraining; SOTS~\citep{li2018benchmarking} for dehazing; GoPro~\citep{nah2017deep} for deblurring; and LOL-v1~\citep{wei2018deep} for low-light enhancement. Unlike CDD-11, each image in this setting corresponds to a single degradation type. This setting evaluates whether \textsc{DFLoRA} can maintain strong task-specific restoration capability across heterogeneous degradation types within a unified network. Detailed dataset configurations for both settings are provided in Appendix~\ref{app:datasets}.

\paragraph{Implementation Details.}
We train \textsc{DFLoRA} with three complementary objectives, including pixel-space reconstruction for image fidelity, frequency-domain reconstruction for structural and high-frequency consistency, and degradation-factor supervision for learning the factor coefficients in Sec.~\ref{sec:factorization}. Training progressively transitions from ground-truth factor compositions to DFO-predicted coefficients, while inference relies entirely on the predicted coefficients. Detailed loss formulations and training configurations are provided in Appendix~\ref{app:implementation}.

\subsection{Composite Degradation Restoration}
\label{sec:composite_results}

\begin{table}[t]
\centering
\caption{Quantitative comparison under the composite degradation setting. Table~\ref{tab:baseline_sources} lists the source of each baseline result. PSNR (dB) / SSIM are reported. Higher values indicate better restoration
quality. Bold and underlined values denote the \textbf{best} and \underline{second-best} results.}

\label{tab:cdd11_main}
\resizebox{\linewidth}{!}{%
\begin{tabular}{lccccc}
\toprule
\multirow{2}{*}{Method} & Single & Double & Triple & Composite & Avg. \\
& PSNR/SSIM & PSNR/SSIM & PSNR/SSIM & PSNR/SSIM & PSNR/SSIM \\
\midrule
AirNet~\citep{li2022all} & 25.59/.885 & 22.97/.796 & 22.02/.716 & 22.70/.773 & 23.75/.814 \\
PromptIR~\citep{potlapalli2023promptir} & 28.88/.920 & 24.46/.834 & 23.53/.750 & 24.19/.810 & 25.90/.850 \\
WGWSNet~\citep{zhu2023learning} & 29.97/.923 & 25.76/.850 & 23.93/.772 & 25.24/.828 & 26.96/.863 \\
OneRestore~\citep{guo2024onerestore} & 31.81/.939 & 27.65/.871 & 25.23/.796 & 26.96/.850 & 28.72/.882 \\
MoCE-IR-S~\citep{zamfir2025complexity} & 32.53/.941 & 27.73/.869 & 25.40/.790 & 27.06/.846 & 29.05/.881 \\
MIRAGE~\citep{ren2026efficient} & 32.79/.944 & 28.00/.875 & 25.73/.800 & 27.35/.854 & 29.33/.887 \\
DCPT-NAFNet~\citep{hu2025universal} & \underline{34.50}/\underline{.947} & 29.33/\underline{.881} & 26.31/.806 & 28.47/.859 & 30.66/.891 \\
CDIR-S~\citep{cui2026cdir} & \underline{34.50}/.946 & \underline{29.56}/\underline{.881} & \underline{26.39}/\underline{.808} & \underline{28.65}/\underline{.860} & \underline{30.78}/\underline{.892} \\
\textbf{DFLoRA (Ours)}
& \textbf{36.15/.952} & \textbf{30.70/.891} & \textbf{27.01/.820} & \textbf{29.65/.870} & \textbf{32.01/.900} \\
\bottomrule
\end{tabular}%
}
\end{table}

\begin{figure}[t]
  \centering
  \includegraphics[width=\linewidth]{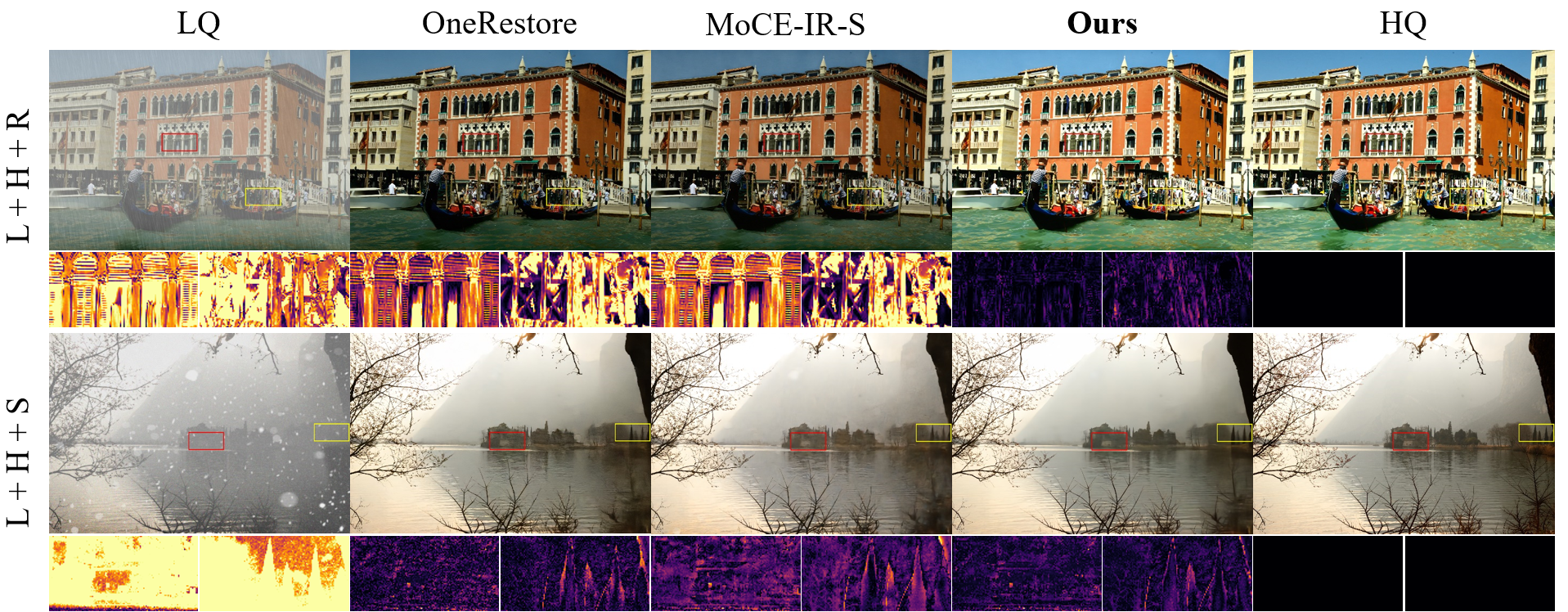}
  \caption{Visual comparison on CDD-11 under triple degradations (low-haze-rain / low-haze-snow). Insets show error maps relative to HQ for the marked $128 \times 64$ patches, and brighter colors indicate larger errors.}
  \label{fig:cdd11_visual}
\end{figure}

We compare \textsc{DFLoRA} with representative all-in-one and composite image restoration methods in Table~\ref{tab:cdd11_main}. \textsc{DFLoRA} achieves the best overall performance, reaching an average PSNR/SSIM of $32.01$~dB/$0.900$ and outperforming CDIR-S~\citep{cui2026cdir}, the strongest competing method in average PSNR, by $1.23$~dB. The improvement remains consistent as degradation complexity increases, with \textsc{DFLoRA} achieving $36.15$, $30.70$, and $27.01$~dB on single-, double-, and triple-degradation cases, respectively. On the composite subset, it further improves PSNR from $28.65$ to $29.65$~dB and SSIM from $0.860$ to $0.870$. These results support the effectiveness of explicitly decomposing composite degradations into constituent factors and translating the inferred degradation composition into factor-specific restoration behavior. \textsc{DFLoRA} achieves this performance with 29.7M parameters and 64.77 GFLOPs at a $224\times224$ input resolution. As shown in Fig.~\ref{fig:cdd11_visual}, it also more effectively suppresses co-occurring degradation effects while preserving structural details and local contrast.

\subsection{Multi-Single-Degradation Restoration}
\label{sec:multi_single_results}

\begin{table}[t]
\centering
\caption{Quantitative comparison under the multi-single-degradation setting. Table~\ref{tab:baseline_sources} lists the source of each baseline result. PSNR (dB) / SSIM are reported. Higher values indicate better restoration quality. Bold and underlined values denote the \textbf{best} and \underline{second-best} results.}
\label{tab:aio5_main}
\resizebox{\linewidth}{!}{%
\begin{tabular}{lcccccc}
\toprule
\multirow{2}{*}{Method}
& Denoising & Deraining & Dehazing & Deblurring & Low-light & Avg. \\
& PSNR/SSIM & PSNR/SSIM & PSNR/SSIM & PSNR/SSIM & PSNR/SSIM & PSNR/SSIM \\
\midrule
AirNet~\citep{li2022all}
& 30.91/.882 & 32.98/.951 & 21.04/.884 & 24.35/.781 & 18.18/.735 & 25.49/.847 \\
Restormer~\citep{zamir2022restormer}
& 31.49/.884 & 34.81/.962 & 24.09/.927 & 27.22/.829 & 20.41/.806 & 27.60/.881 \\
PromptIR~\citep{potlapalli2023promptir}
& 31.47/.886 & 36.37/.970 & 26.54/.949 & 28.71/.881 & 22.68/.832 & 29.15/.904 \\
InstructIR~\citep{conde2024instructir}
& 31.40/.887 & 36.84/.973 & 27.10/.956 & 29.40/.886 & 23.00/.836 & 29.55/.907 \\
AdaIR~\citep{cui2025adair}
& 31.35/.888 & 38.02/.981 & 30.53/.978 & 28.12/.858 & 23.00/.845 & 30.20/.910 \\
MoCE-IR~\citep{zamfir2025complexity}
& 31.34/.887 & 38.04/\underline{.982} & 30.48/.974 & \textbf{30.05}/\textbf{.899} & 23.00/\underline{.852} & 30.58/\underline{.919} \\
DFPIR~\citep{tian2025degradation}
& 31.29/.889 & 37.62/.978 & \underline{31.64}/\underline{.979} & 28.82/.873 & \textbf{23.82}/.843 & 30.64/.913 \\
FIT~\citep{he2026bend}
& \textbf{31.57}/\underline{.893} & \textbf{38.56}/\textbf{.983} & 30.81/\underline{.979} & 29.52/.890 & 23.13/.848 & \underline{30.72}/\underline{.919} \\

\textbf{DFLoRA (Ours)}
& \underline{31.53}/\textbf{.894}
& \underline{38.07}/\underline{.982}
& \textbf{32.97}/\textbf{.982}
& \underline{29.79}/\underline{.892}
& \underline{23.25}/\textbf{.861}
& \textbf{31.12}/\textbf{.922} \\

\bottomrule
\end{tabular}%
}
\end{table}

\begin{figure}[t]
  \centering
  \includegraphics[width=\linewidth]{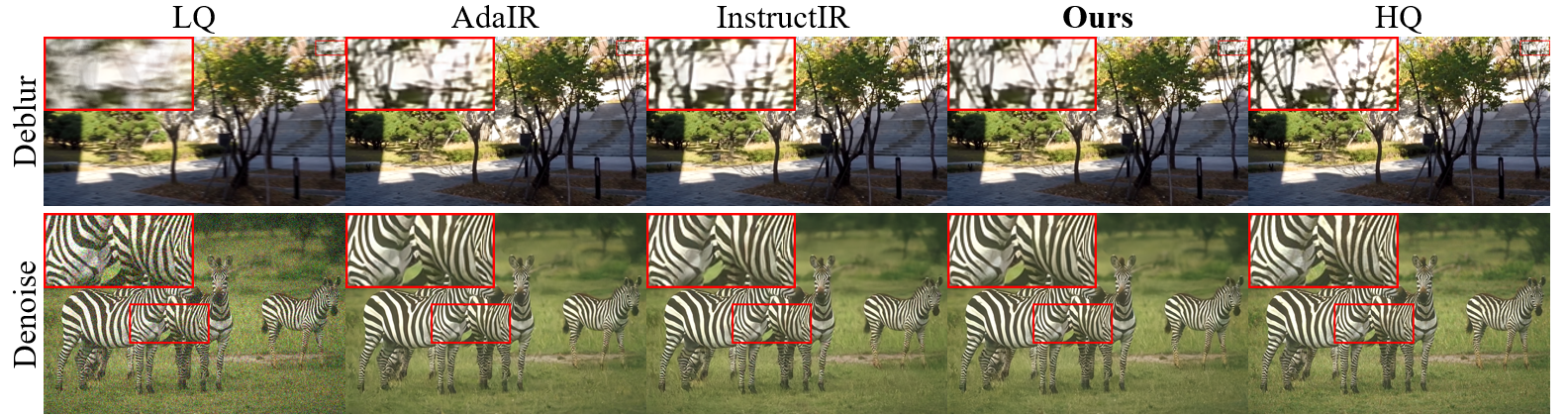}
  \caption{Visual comparison on deblurring (top) and denoising (bottom) in the multi-single-degradation setting. Insets show $128 \times 64$ patches from the red-boxed regions.}
  \label{fig:aio5_visual}
\end{figure}

We further evaluate \textsc{DFLoRA} across five single-degradation restoration tasks and compare it with representative single-task and all-in-one restoration methods in Table~\ref{tab:aio5_main}. \textsc{DFLoRA} achieves the best average performance at $31.12$~dB/$0.922$, improving the average PSNR of FIT~\citep{he2026bend} by $0.40$~dB while also obtaining the highest average SSIM. It achieves the best dehazing result at $32.97$~dB/$0.982$ and the highest SSIM on denoising ($0.894$) and low-light enhancement ($0.861$), while remaining competitive on deraining and deblurring. These results show that \textsc{DFLoRA} is not restricted to composite-degradation inputs and can maintain effective task-specific restoration across heterogeneous degradation types within a unified network. The qualitative examples in Fig.~\ref{fig:aio5_visual} further show sharper structures and cleaner local details without obvious restoration artifacts.

\subsection{Ablation Studies}
\label{sec:ablation}

\subsubsection{Factor-Specific LoRA}
\label{sec:abl_fra}

\paragraph{Component ablation.}
We first examine how the components of \textsc{DFLoRA} contribute
to factor-specific restoration. Table~\ref{tab:ablation_fra}
compares \textsc{DFLoRA} with three variants.
(1) \textbf{Baseline} removes DFO, restoration context, and
factor-specific LoRA and uses no factor supervision.
(2) \textbf{w/o factor-specific LoRA} removes factor-specific
LoRA branches and uses the shared K/V projections, while retaining
DFO, stage-conditioned restoration context, and factor supervision.
(3) \textbf{w/o factor supervision} retains factor-specific LoRA branches
and removes $\mathcal{L}_{\mathrm{fac}}$ during training.

The results are reported in Table~\ref{tab:ablation_fra}. Introducing DFO and restoration context improves the average PSNR from $31.648$ to $31.873$~dB, confirming that the intermediate restoration representation contains useful degradation information. Adding factor-specific LoRA further increases the average PSNR to $32.012$~dB, with only $0.52$M additional parameters over the preceding variant. The same trend is observed on the composite subset, where PSNR improves from $29.540$ to $29.647$~dB. Removing $\mathcal{L}_{\mathrm{fac}}$ while retaining factor-specific branches reduces average PSNR to 31.869~dB and composite-subset PSNR to 29.521~dB. At the same branch capacity, explicitly associating each restoration branch with its corresponding degradation factor improves restoration performance.

These results demonstrate that \textsc{DFLoRA} makes more effective use of explicitly decomposed degradation factors through factor-specific LoRA, associating each factor with a dedicated low-rank adaptation instead of using the factors only as a common conditioning signal.

\paragraph{Specialization of factor-specific adaptations.}
We test whether each adaptation contributes selectively to tasks
containing its assigned degradation factor. In the frozen
\textsc{DFLoRA} model, we set one factor coefficient at a time to
zero and evaluate all CDD-11 tasks. This removes the corresponding
response from the composition in Eq.~(\ref{eq:adaptation_composition}). On tasks containing the
corresponding factor, the mean PSNR drop is 0.47~dB for rain,
0.20~dB for haze, 0.16~dB for snow, and 0.03~dB for low-light.
On each task without that factor, the absolute change in task-average
PSNR is at most 0.023~dB. The effect of disabling an adaptation is
thus concentrated on tasks containing its assigned factor.

We next test whether restoration also depends on the adaptation
assigned to each route. We swap the LoRA weights of two routes while
keeping the factor coefficients and other parameters fixed.
For each swap, we measure the mean PSNR drop across the two
corresponding single-degradation tasks. The drop is 5.7~dB for the snow and low-light pair and 1.0~dB for the rain and
haze pair. For both pairs, the original assignment yields higher
mean PSNR under the same factor coefficients, supporting a functional
correspondence between the tested degradation factors and their
learned adaptations.

\begin{table}[t]
\centering

\begin{minipage}[t]{0.48\linewidth}

\centering
\caption{Ablation of factor-specific LoRA and factor supervision.
Comp. and Avg. report PSNR (dB) on the composite subset and across
all 11 tasks, respectively. $\Delta P$ denotes additional parameters
(M) relative to the baseline.}
\label{tab:ablation_fra}

\footnotesize
\setlength{\tabcolsep}{2.0pt}
\begin{tabular}{lccc}
\toprule
Setting & Comp. & Avg. & $\Delta P$ \\
\midrule
Baseline                 & 29.329 & 31.648 & --    \\
w/o factor-specific LoRA & 29.540 & 31.873 & +6.93 \\
w/o factor supervision   & 29.521 & 31.869 & +7.45 \\

\textbf{DFLoRA}   & \textbf{29.647} & \textbf{32.012} & +7.45 \\
\bottomrule
\end{tabular}
\end{minipage}
\hfill
\begin{minipage}[t]{0.48\linewidth}
\centering
\caption{Analysis of DFO. Max cross-factor cos. measures inter-factor similarity; 11-way centroid measures degradation classification accuracy; composition exact-match measures complete factor-set prediction accuracy.}
\label{tab:ablation_dfo}

\footnotesize
\setlength{\tabcolsep}{3.0pt}
\begin{tabular}{lcc}
\toprule
Metric & w/o DFO & DFO \\
\midrule
Max cross-factor cos.
& 0.712 & 0.090 \\

11-way centroid (\%)
& 67.9 & 98.8 \\

Composition exact-match (\%)
& -- & 99.00 \\
\bottomrule
\end{tabular}
\end{minipage}

\end{table}

\subsubsection{Degradation Factor Organization and Composition}
\label{sec:abl_dfo}

\begin{figure}[t]
\begin{minipage}[t]{0.48\linewidth}
\centering
\includegraphics[
    width=\linewidth,
    height=4cm,
    keepaspectratio
]{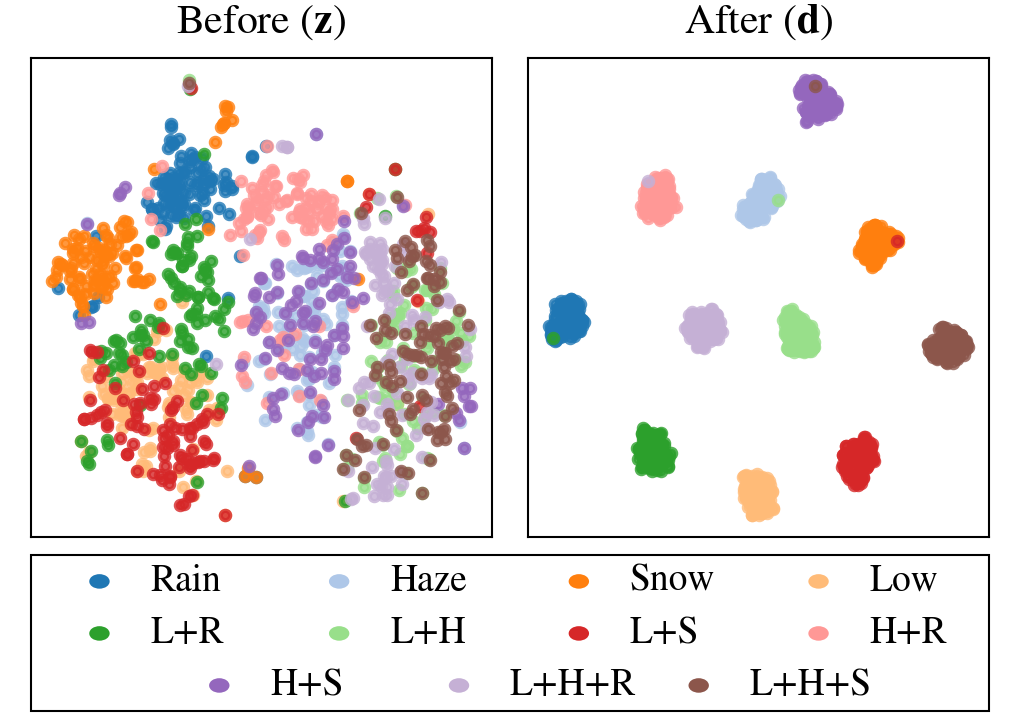}
\caption{t-SNE visualization of the bottleneck features colored
by the eleven degradation conditions, before ($\mathbf{z}$) and after
($\mathbf{d}$) DFO.}
\label{fig:factor_organization}
\end{minipage}
\hfill
\begin{minipage}[t]{0.48\linewidth}
\centering
\includegraphics[
    width=\linewidth,
    height=4cm,
    keepaspectratio]{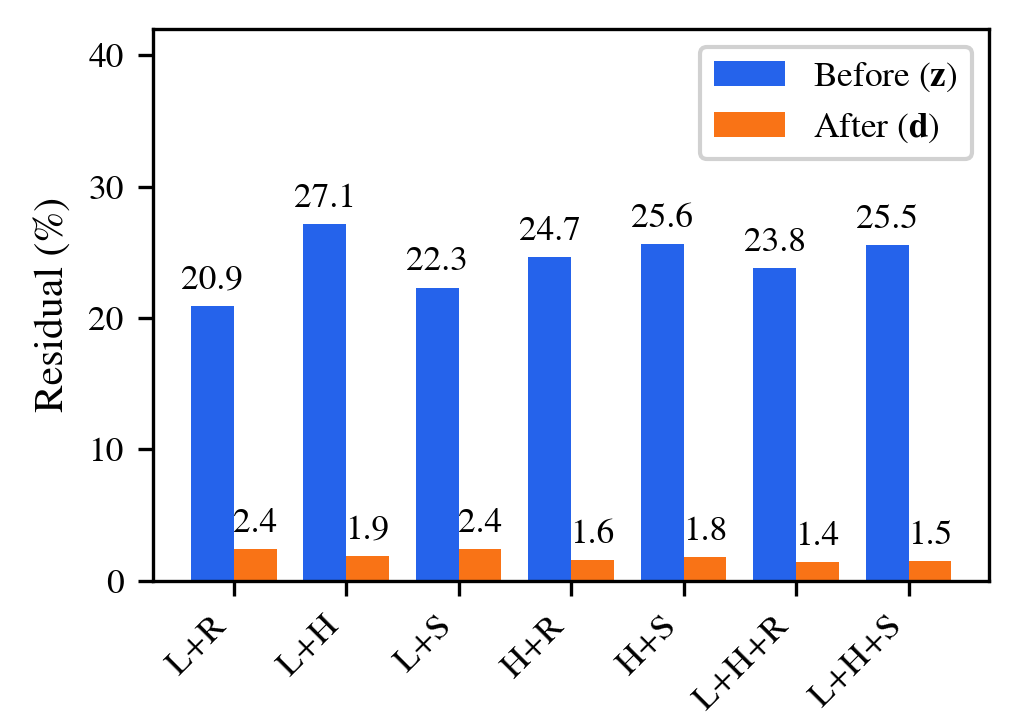}
\caption{Reconstruction residual of composite features on the
span of their constituent factors, before ($\mathbf{z}$) and after
($\mathbf{d}$) DFO.}
\label{fig:factor_composition}
\end{minipage}
\end{figure}

\paragraph{Factor Organization.}
We next examine whether DFO transforms the implicit degradation information encoded in the intermediate representation of \textsc{DFLoRA} into a more structured factor representation. We compare the original bottleneck descriptor $\mathbf{z}$ with the organized representation $\mathbf{d}$ produced by DFO. Factor organization is evaluated using the maximum cross-factor cosine similarity, 11-way nearest-centroid classification accuracy, and exact-match accuracy of the predicted factor composition. Detailed evaluation protocols are provided in Appendix~\ref{app:representation}.

As reported in Table~\ref{tab:ablation_dfo}, the maximum cross-factor cosine similarity decreases substantially from $0.712$ to $0.090$, indicating stronger separation among degradation factors. Meanwhile, nearest-centroid accuracy increases from $67.9\%$ to $98.8\%$, and the predicted factor composition reaches $99.00\%$ exact-match accuracy. Fig.~\ref{fig:factor_organization} provides a complementary visualization, showing that the representation after DFO exhibits substantially more organized degradation-dependent clusters than the original bottleneck representation. These results show that DFO restructures the degradation information already present in the intermediate restoration representation into an explicit factor representation suitable for subsequent factor-specific adaptation.

\paragraph{Factor Composition.}
We further investigate whether the organized representation exhibits the compositional structure assumed by \textsc{DFLoRA}. For each composite degradation, we construct a constituent subspace by combining the principal-component bases of its constituent single-degradation tasks. We project the centered composite features onto this subspace and measure the normalized squared reconstruction residual, averaged over samples. A lower residual indicates that the constituent subspace captures more of the composite feature variation.

As shown in Fig.~\ref{fig:factor_composition}, DFO reduces the reconstruction residual from $20.9\%$--$27.1\%$ for the original representation $\mathbf{z}$ to only $1.4\%$--$2.4\%$ for the organized representation $\mathbf{d}$. This substantial reduction indicates that composite feature variation is more closely captured by the constituent single-degradation subspaces after DFO. Together with the restoration ablations above, this analysis supports the decomposition-to-adaptation formulation of \textsc{DFLoRA}, in which the inferred degradation composition directly determines the composition of factor-specific restoration adaptations.

\subsection{Generalization to Real-World Scenes}
\label{sec:real_uav}

\begin{wraptable}{r}{0.48\linewidth}
\centering
\begingroup

\caption{Results on real UAV footage. Accuracy is the percentage of
frames for which all factor predictions from \textsc{DFLoRA}
match the labels. The last three columns report mean
BRISQUE (lower is better).}
\label{tab:real_uav}
\footnotesize
\setlength{\tabcolsep}{2pt}
\resizebox{\linewidth}{!}{%
  \begin{tabular}{@{}ccccc@{}}
  \toprule
  Frames & Accuracy & OneRestore & MoCE-IR-S & \textsc{DFLoRA} \\
  \midrule
  282 & 65.6\% & 27.14 & 24.61 & \textbf{24.23} \\
  \bottomrule
  \end{tabular}%
}
\endgroup
\end{wraptable}

We evaluate generalization to real scenes by applying \textsc{DFLoRA}
trained on CDD-11 to 282 frames from 10 UAV videos captured in real foggy scenes
without additional fine-tuning. The evaluation includes 143 frames with
haze and 139 with both haze and low-light. The frames cover residential
neighborhoods, industrial areas, waterfronts, streets, and highways.
Flight altitudes and viewing angles vary across the videos, and lighting
conditions range from overcast daylight to dusk. We assign weak factor
labels at the sequence level based on weather and illumination conditions
and verify them manually.  We compare \textsc{DFLoRA} with OneRestore~\cite{guo2024onerestore}
and MoCE-IR-S~\citep{zamfir2025complexity} on the same frames. Since paired clean images are unavailable, we evaluate all three methods on the same frames using BRISQUE, a no-reference
image quality metric for which lower scores are better.

As shown in Table~\ref{tab:real_uav}, \textsc{DFLoRA} achieves the lowest mean
BRISQUE score of 24.23, compared with 24.61 for MoCE-IR-S and 27.14
for OneRestore. Its predicted
factor composition agrees with the labels on 65.6\%
of frames. These results demonstrate that \textsc{DFLoRA} generalizes from
synthetic training data to real-world foggy scenes without additional
fine-tuning. Qualitative results are provided in Appendix~\ref{app:qualitative_real}

\iffalse
\begin{table}[t]
\centering
\caption{Efficiency comparison at 224$\times$224. FLOPs and latency are
measured with batch size 1 on an RTX 5880 Ada GPU. CDD-11 average PSNR is
included for reference.}
\label{tab:efficiency}
\resizebox{\linewidth}{!}{%
\begin{tabular}{lcccc}
\toprule
Method & Params (M) & FLOPs (G) & Latency (ms) & CDD-11 PSNR (dB) \\
\midrule
OneRestore~\citep{guo2024onerestore} & 6.0 & 8.91 & 11.4 & 28.72 \\
MIRAGE~\citep{ren2026efficient} & 9.7 & 26.71 & 39.9 & 29.33 \\
MoCE-IR-S~\citep{zamfir2025complexity} & 11.5 & 34.53 & 44.2 & 29.05 \\
\textbf{DFLoRA (Ours)} & \textbf{29.7} & \textbf{64.77} & \textbf{38.9} & \textbf{32.01} \\
PromptIR~\citep{potlapalli2023promptir} & 35.6 & 132.23 & 39.6 & 25.90 \\
DCPT-NAFNet~\citep{hu2025universal} & 67.9 & 48.30 & 18.6 & 30.66 \\
\bottomrule
\end{tabular}%
}
\end{table}
\fi

\section{Conclusion}
\label{sec:conclusion}

In this work, we revisit all-in-one image restoration from the perspective of degradation composition. We observe that restoration backbones already encode rich degradation-factor information, but this information is not explicitly organized into reusable factors. Based on this observation, we propose \textsc{DFLoRA}, which explicitly organizes the latent degradation representation into fundamental factors and their composition coefficients, assigns each factor a dedicated low-rank restoration adaptation, and composes these adaptations according to the inferred degradation composition. This establishes a direct correspondence between degradation factors and restoration capabilities, allowing the same factor-specific adaptation to be reused across different composite conditions. Experiments on CDD-11 demonstrate improvements across diverse degradation combinations, while the multi-single-degradation evaluation demonstrates general restoration capability. Overall, \textsc{DFLoRA} provides a factor-level perspective on image restoration under composite degradations by explicitly relating the composition of degradation factors to the composition of restoration adaptations.

\subsection*{AI use statement}
\label{sec:ai_use_statement}
In this work, we used generative AI tools to assist with translation and to aid and polish writing. All AI-assisted translations and edits were carefully reviewed by the authors for accuracy and consistency with the intended technical meaning. We take responsibility for the final content of this work, including text, claims, or artifacts produced with the aid of generative AI.

\subsection*{Reproducibility statement}
We describe the datasets, preprocessing procedures, network
architecture, and training configurations in
Appendix~\ref{app:experimental_details}.
The protocols for our representation analyses are provided in
Appendix~\ref{app:representation}.
Our code is publicly available at
\url{https://github.com/mayerlee0202/DFLoRA}.
\subsubsection*{Acknowledgments}
This work was supported in part by the National Natural Science
Foundation of China under Grants 62576241, 62172127, and 62436002,
in part by the Science and Technology Innovation Program of Xiongan
New Area under Grant 2025XAGG0039, and in part by the Tianjin Natural
Science Funds for Distinguished Young Scholar under Grant 23JCJQJC00270.

\bibliography{main}
\bibliographystyle{iclr2027_conference}

\appendix
\raggedbottom
\section{Experimental Details}
\label{app:experimental_details}

\subsection{Datasets}
\label{app:datasets}

\paragraph{Composite degradation setting.} For the composite degradation setting, we train and evaluate our model on the CDD-11 benchmark~\citep{guo2024onerestore}, which covers eleven degradation
tasks constructed from four elementary factors: rain, haze, snow, and
low-light. The training set contains 1,183 image pairs per task
(13,013 pairs in total), where each degraded image is paired with its
clean counterpart. During training, we randomly crop paired patches of
$256\times256$ from the degraded and clean images with spatial
alignment, and apply random horizontal/vertical flipping and
$90^{\circ}$ rotation. The test set contains 200 images per task (2,200 in
total), and we evaluate on the full-resolution images without
cropping.

\paragraph{Multi-single-degradation setting.} For the multi-single-degradation setting, we train on the all-in-one training set used by prior methods, which pools 5,144 denoising pairs from BSD400\citep{arbelaez2010contour} and WED \citep{ma2016waterloo}, 200 deraining pairs from Rain100L~\citep{yang2019joint}, 72,135 hazy images from SOTS~\citep{li2018benchmarking}, 2,103 blurry pairs from GoPro~\citep{nah2017deep}, and 485 low-light pairs from LOL-v1~\citep{wei2018deep}. Since the five tasks differ substantially in dataset size, we balance their contributions by repeating each task's pool a fixed number of times per epoch. We use repetition factors of $3$, $120$, $1$, $1$, and $200$ for denoising, deraining, dehazing, deblurring, and low-light enhancement, respectively, yielding 210,670 samples per epoch. We apply the same data augmentation as in CDD-11 training, including $256\times256$ paired random cropping, flipping, and rotation. For evaluation, we use BSD68 for denoising, Rain100L~\citep{yang2019joint} for deraining, SOTS~\citep{li2018benchmarking} for dehazing, GoPro~\citep{nah2017deep} for deblurring, and LOL-v1~\citep{wei2018deep} for low-light enhancement. Gaussian noise with $\sigma=25$ is synthesized from the clean BSD68 images during testing. All test images are processed at their original resolution.

\subsection{Implementation Details and Training Protocol}
\label{app:implementation}

\subsubsection{Implementation Details}
\paragraph{Composite degradation setting.}
The full model adopts a U-Net architecture with a channel width of 48
and transformer blocks as the basic building units. The encoder,
bottleneck, and decoder contain $[4,6,6]$, $8$, and $[6,6,4]$ blocks,
respectively, with $[1,2,4]$ attention heads in the encoder stages and
8 heads in the bottleneck. The decoder integrates transformer blocks with the proposed
factor-specific restoration adaptation modules and feed-forward
networks for degradation-aware restoration. Each
factor-specific restoration adaptation employs a low-rank branch with
rank 8. The LoRA residual scale in Eq.~(\ref{eq:factor_kv})
is set to $\gamma=8$.
The logit scale in Eq.~(\ref{eq:factor_coeff}) is
computed as $\tau=\min(\exp(t_\tau),100)$, where
$t_\tau$ is a learnable scalar initialized to zero,
giving an initial scale of $\tau=1$. The feed-forward expansion factor is 2.66. The degradation factor organizer produces a 384-dimensional factor representation for four elementary degradation factors. The factor matching module estimates four factor composition coefficients that jointly represent the eleven degradation conditions in CDD-11. The full model contains 29.7M parameters in total.

\paragraph{Multi-single-degradation setting.} We use the same backbone architecture with five degradation factors corresponding to denoising, deraining, dehazing, deblurring, and low-light enhancement. Each input has a single ground-truth degradation label. The matching head predicts a softmax distribution over the five factors, whose probabilities serve as the predicted composition coefficients for the decoder. The matching-guided low-rank adaptation mechanism otherwise remains the same as in the composite setting.

\subsubsection{Training Protocol}
\paragraph{Composite degradation setting.} We train the model with the
AdamW optimizer ($\beta_1{=}0.9$, $\beta_2{=}0.999$, weight decay
$10^{-3}$) for 1.2M iterations with a batch size of 6 on 2 GPUs. The learning
rate starts from $10^{-3}$ with 1,000 warm-up iterations and follows
a cosine annealing schedule down to $10^{-7}$, with gradient clipping
at norm 0.5. The total loss is defined as
\begin{equation}
\mathcal{L} = \mathcal{L}_{\mathrm{rec}}
+ \lambda_1\,\mathcal{L}_{\mathrm{fft}}
+ \lambda_2\,\mathcal{L}_{\mathrm{fac}},
\label{eq:total_loss}
\end{equation}
where $\mathcal{L}_{\mathrm{rec}}$ denotes the $\ell_1$
reconstruction loss, $\mathcal{L}_{\mathrm{fft}}$ the
frequency-domain loss, and $\mathcal{L}_{\mathrm{fac}}$ the
factor-matching supervision. For the composite setting,
$\lambda_1{=}0.125$, $\lambda_2{=}1$, and $\mathcal{L}_{\mathrm{fac}}$
is a multi-label binary cross-entropy loss over the factor
coefficients,
\begin{equation}
\mathcal{L}_{\mathrm{fac}}
= -\frac{1}{K}\sum_{k=1}^{K}
\Big[ c_k \log \sigma(\ell_k)
+ (1-c_k) \log \big(1-\sigma(\ell_k)\big) \Big],
\label{eq:match_loss}
\end{equation}
where $K{=}4$, $c_k$ denotes the ground-truth coefficient of the
$k$-th factor, and $\ell_k$ the predicted logit. The two supervision
paths are deliberately separated. $\mathcal{L}_{\mathrm{fac}}$ is
applied only to a detached degradation-readout branch, so that it is
dedicated to learning factor decomposition without disturbing the
restoration features, while $\mathcal{L}_{\mathrm{rec}}$ and
$\mathcal{L}_{\mathrm{fft}}$ are dedicated to restoration quality.

We adopt a matching curriculum.
Throughout training, $\mathcal{L}_{\mathrm{fac}}$ remains
supervised by ground-truth factor labels.
For the first 320K iterations, the decoder uses ground-truth
factor coefficients. These coefficients are then gradually
mixed with predicted coefficients until iteration 800K,
after which the decoder uses only predicted coefficients. The initial ground-truth guidance stabilizes restoration training by preventing unreliable early factor predictions from misleading the composition of factor-specific adaptations.

\paragraph{Multi-single-degradation setting.} We use the same optimizer
and learning-rate schedule and train for 600K iterations with a batch
size of 6 on 2 GPUs. The objective combines the same $\ell_1$ and
frequency-domain losses with a cross-entropy task-classification loss
with weight 0.1 for the five-way factor matching. The matching
curriculum uses ground-truth labels for the first 75K iterations and
mixes in predictions until iteration 225K. In this setting, the matching head is a five-way classifier.
Its softmax outputs define the predicted composition
coefficients for the five factors, replacing the independent
sigmoid outputs used in the composite setting.
The decoder uses these predictions according to the
curriculum described above and exclusively at inference.
The classification loss remains supervised by ground-truth
task labels throughout training.

\subsection{Sources of Baseline Results}
\label{app:baseline_sources}

Table~\ref{tab:baseline_sources} lists the sources of
the baseline scores reported in Tables~\ref{tab:cdd11_main}
and~\ref{tab:aio5_main}. For checkpoint evaluations, we used the
official checkpoints and the authors' evaluation code.

\begin{table}[htbp]
\centering

\caption{Sources of baseline results by benchmark.}
\label{tab:baseline_sources}
\footnotesize
\begin{tabular}{@{}p{0.12\linewidth}p{0.34\linewidth}p{0.46\linewidth}@{}}
\toprule
Benchmark & Methods & Source of reported scores \\
\midrule
CDD-11
& AirNet, PromptIR, WGWSNet
& Commonly reported per-task scores~\citep{zamfir2025complexity,ren2026efficient},
with average scores matching the CDD-11 retraining results
reported in OneRestore~\citep{guo2024onerestore}. \\
& CDIR-S
& Results reported in the original paper~\citep{cui2026cdir}. \\
& OneRestore, MoCE-IR-S, MIRAGE, DCPT-NAFNet
& Our evaluation of official checkpoints. \\
\midrule
Five-task
& AirNet, Restormer
& Commonly reported per-task scores~\citep{zhang2023ingredient,conde2024instructir,zamfir2025complexity,tian2025degradation}. \\
& PromptIR, AdaIR
& Commonly reported per-task scores~\citep{he2026bend,zhang2026clearair}. \\
& InstructIR, FIT
& Per-task scores from the respective original papers~\citep{conde2024instructir,he2026bend}. \\
& MoCE-IR, DFPIR
& Our evaluation of official checkpoints. \\
\bottomrule
\end{tabular}
\end{table}

\section{Representation Analysis Protocol}
\label{app:representation}
All analyses are conducted on features extracted on the CDD-11 test set (200 images per task, 2,200 in total). For each image, we record the global spatial average of the bottleneck features of the backbone trained under the composite degradation setting, denoted $\vz$, and the factor representation $\vd$ produced by DFO on top of this bottleneck. Both $\vz$
and $\vd$ are $\ell_2$-normalized before all measurements, and every
classifier or probe is fit on a random 70\% split (seed 42) and
evaluated on the remaining 30\%.

\paragraph{AUC Measurement.} For each of the four degradation factors, we fit a least-squares
linear probe with a bias term to predict its binary presence label.
The eleven degradation-condition labels are converted into
four-dimensional multi-hot labels according to their constituent
factors. We compute the rank-based area under the ROC curve (AUC)
on the held-out split and report the mean across the four factors.
The bottleneck representation $\vz$ achieves a mean per-factor
AUC of $0.997$, indicating that degradation-factor information is
already readily accessible before explicit organization by DFO.

\paragraph{Factor Distinguishability Measurement.} We compute the mean normalized feature for each of the four single-degradation conditions and measure the pairwise cosine similarities between these means. We report the maximum off-diagonal cosine similarity in Table~\ref{tab:ablation_dfo} to quantify the strongest alignment between distinct factor directions. Lower values indicate reduced cross-factor alignment.

\paragraph{11-Way Degradation Classification.} We compute the class
centroid of each of the eleven degradation conditions as the mean of the normalized
training-split features, and classify each held-out sample by its
nearest centroid under cosine similarity. We report the top-1 classification accuracy
over the eleven conditions in Table~\ref{tab:ablation_dfo}.

\paragraph{Composition Exact-Match Accuracy.}
The DFO-predicted coefficients are binarized using
$\hat{y}_k=\mathbb{I}[\alpha_k\geq 0.5]$,
where $\alpha_k$ is the predicted coefficient for the
$k$-th degradation factor, $\mathbb{I}[\cdot]$ is the
indicator function that returns 1 when the condition
holds and 0 otherwise, and $\hat{y}_k$ is the resulting
binary factor-presence prediction.
These predictions are compared against the ground-truth
factor-presence labels. An image is counted as correct
only when all four factor predictions match their
corresponding labels.
We compute this accuracy over all 2,200 CDD-11 test
images, without fitting an additional classifier.
The results are reported in Table~\ref{tab:ablation_dfo}.

\paragraph{Subspace Residual Measurement.} For each degradation condition, we center its normalized features and compute the top $k=10$ principal components as its subspace basis. For a composite condition, we concatenate the bases of its constituent single-degradation conditions and apply QR orthogonalization. We compute the ratio of the squared projection residual to the squared norm of each centered composite feature and average it over samples within that condition. The results are presented in Fig.~\ref{fig:factor_composition}, where lower residuals indicate that the constituent subspaces capture more of the composite feature variation.

\section{Unseen Degradation Combination}
\label{app:unseen_combination}

We evaluate \textsc{DFLoRA} on a degradation combination
excluded from training. We hold out low-light + haze + rain (LHR)
and train on the remaining 10 CDD-11 conditions. The individual
factors are therefore seen during training, while their LHR
combination is unseen. For comparison, we train a control model
on all 11 conditions. After 75{,}000 training steps, we evaluate
both models on the same LHR images. Exact match requires all four
factor predictions, thresholded at 0.5, to agree with the
ground-truth labels.

\begin{table}[htbp]
\centering

\caption{Factor recognition and restoration on unseen LHR compared
with training on all conditions.}
\label{tab:unseen_lhr}
\begin{tabular}{lccc}
\toprule
Training conditions & Exact match & PSNR (dB) & SSIM \\
\midrule
LHR held out & 93.0\% & 26.8321 & 0.8161 \\
All 11 conditions            & 98.0\% & 26.8336 & 0.8166 \\
\bottomrule
\end{tabular}
\end{table}

As shown in Table~\ref{tab:unseen_lhr}, the model trained with LHR
held out achieves 93.0\% factor exact-match accuracy on LHR,
compared with 98.0\% for the model trained on all 11 conditions. Restoration scores
remain close to those of the control on this combination. These results indicate that \textsc{DFLoRA} can generalize from
degradation factors seen during training to their previously unseen
combination in the LHR setting.

\section{Additional Visual Results}
\label{app:qualitative}

\subsection{Visual Results on Composite Degradation Restoration}
\label{app:qualitative_cdd11}

\begin{figure}[H]
    \centering
    \includegraphics[width=\linewidth,height=0.25\textheight,keepaspectratio]{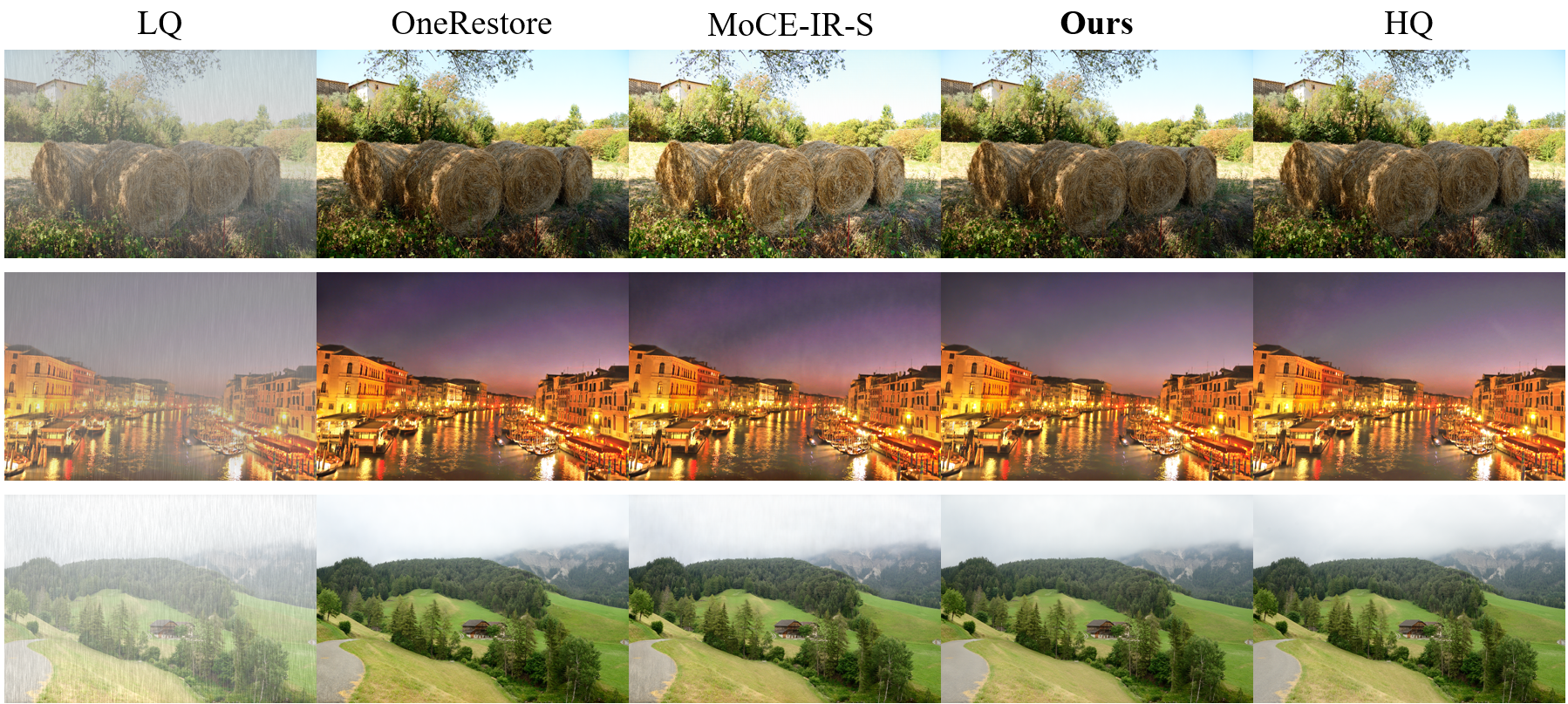}
    \caption{Qualitative comparisons under haze and rain degradation on CDD-11.}
    \label{fig:cdd11_haze_rain}
\end{figure}

\begin{figure}[H]
    \centering
    \includegraphics[width=\linewidth,height=0.25\textheight,keepaspectratio]{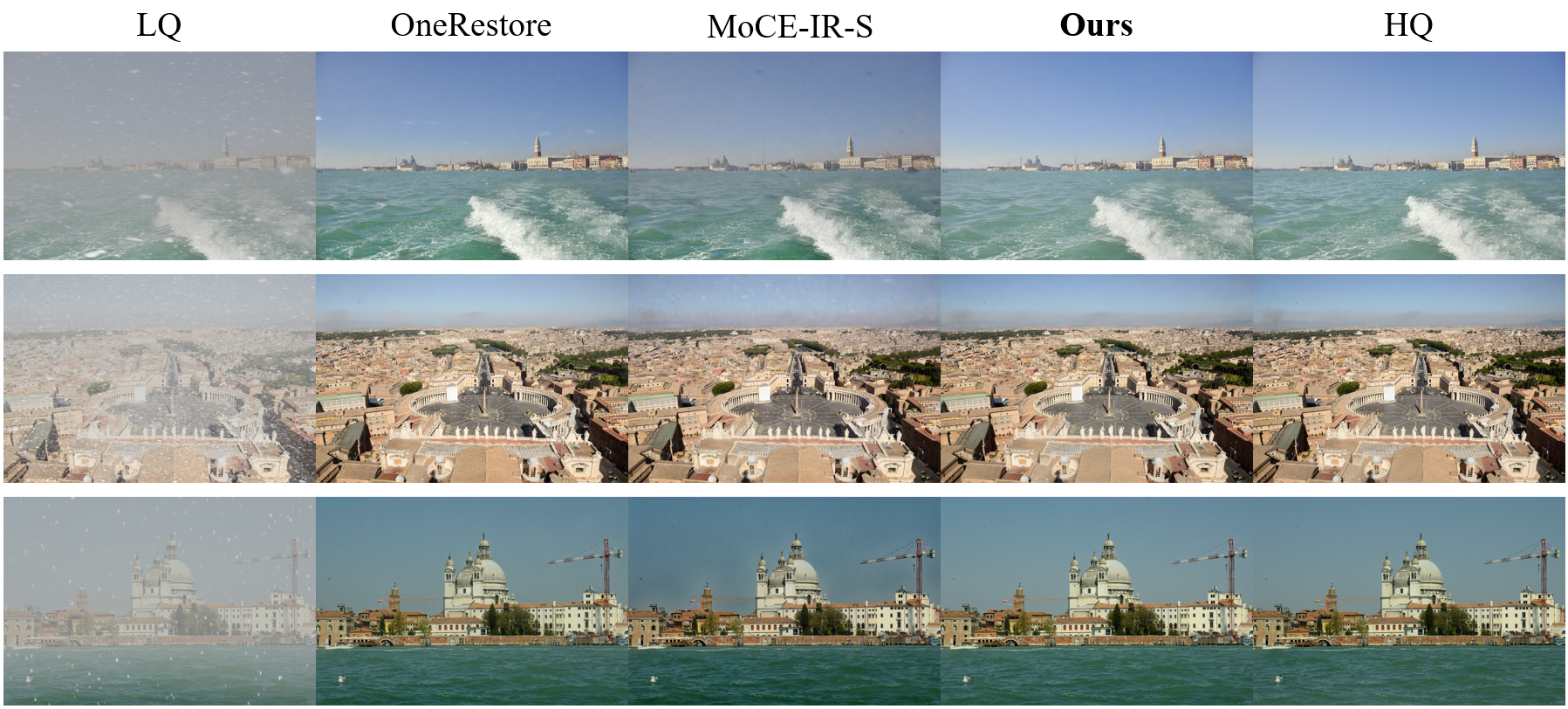}
    \caption{Qualitative comparisons under haze and snow degradation on CDD-11.}
    \label{fig:cdd11_haze_snow}
\end{figure}

\begin{figure}[H]
    \centering
    \includegraphics[width=\linewidth,height=0.25\textheight,keepaspectratio]{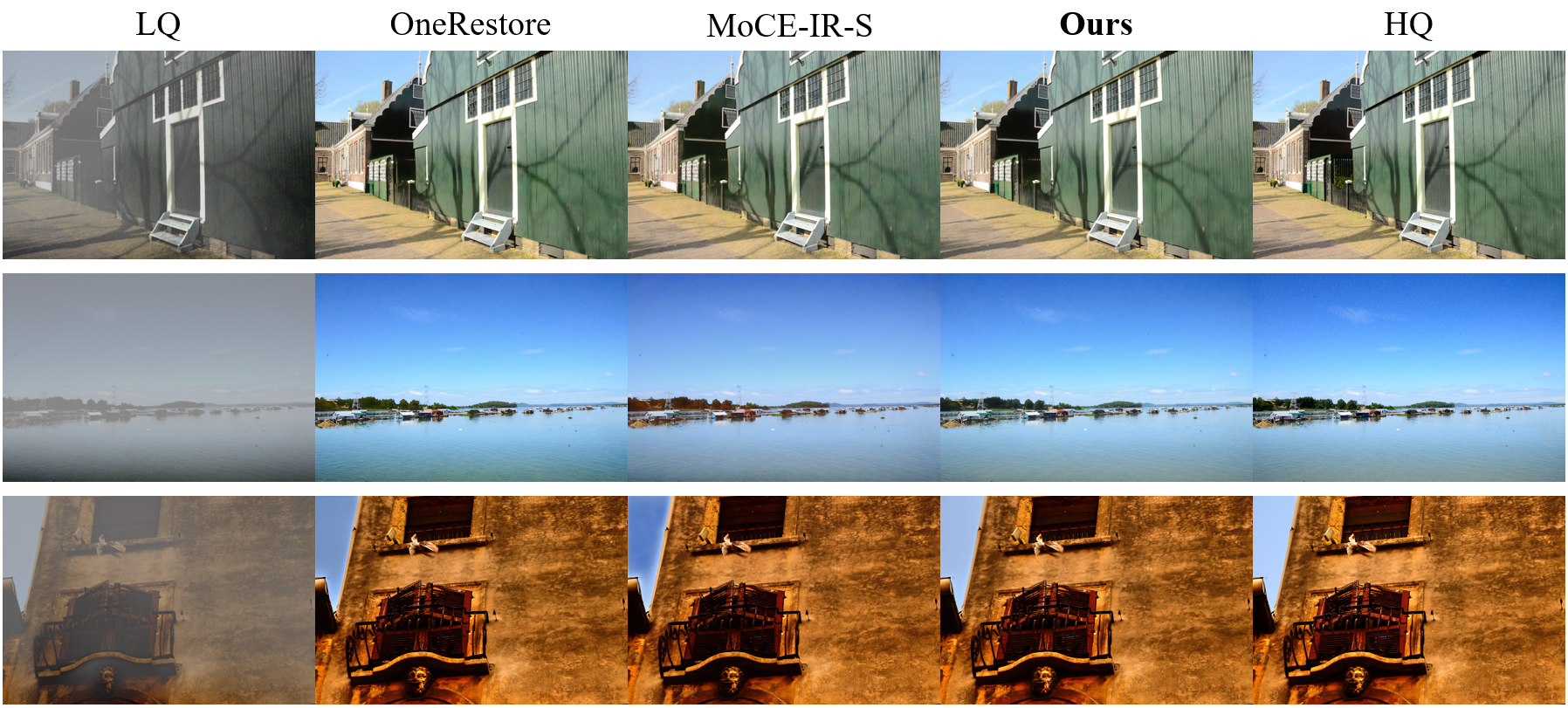}
    \caption{Qualitative comparisons under low-light and haze degradation on CDD-11.}
    \label{fig:cdd11_low_haze}
\end{figure}

\begin{figure}[H]
    \centering
    \includegraphics[width=\linewidth,height=0.25\textheight,keepaspectratio]{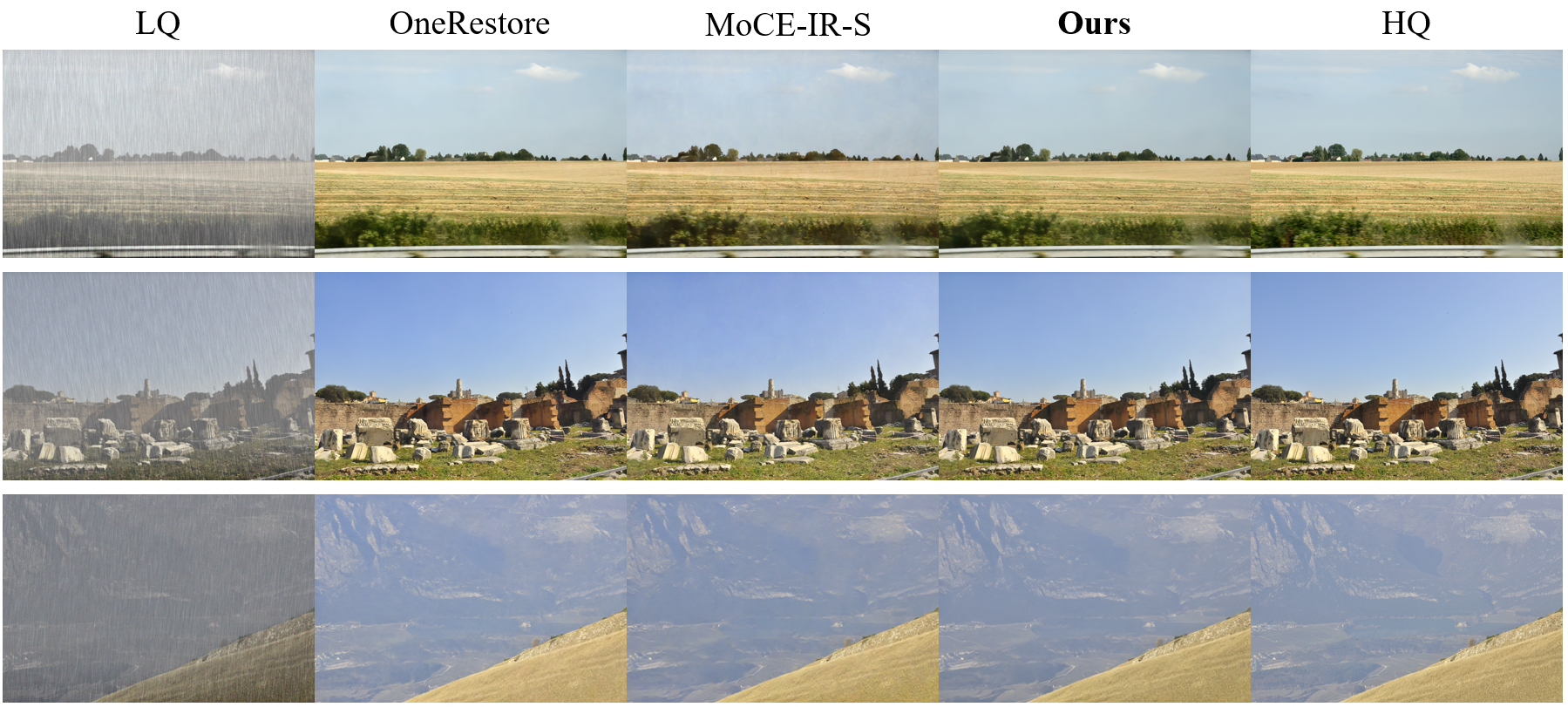}
    \caption{Qualitative comparisons under low-light, haze, and rain degradation on CDD-11.}
    \label{fig:cdd11_low_haze_rain}
\end{figure}

\begin{figure}[H]
    \centering
    \includegraphics[width=\linewidth,height=0.25\textheight,keepaspectratio]{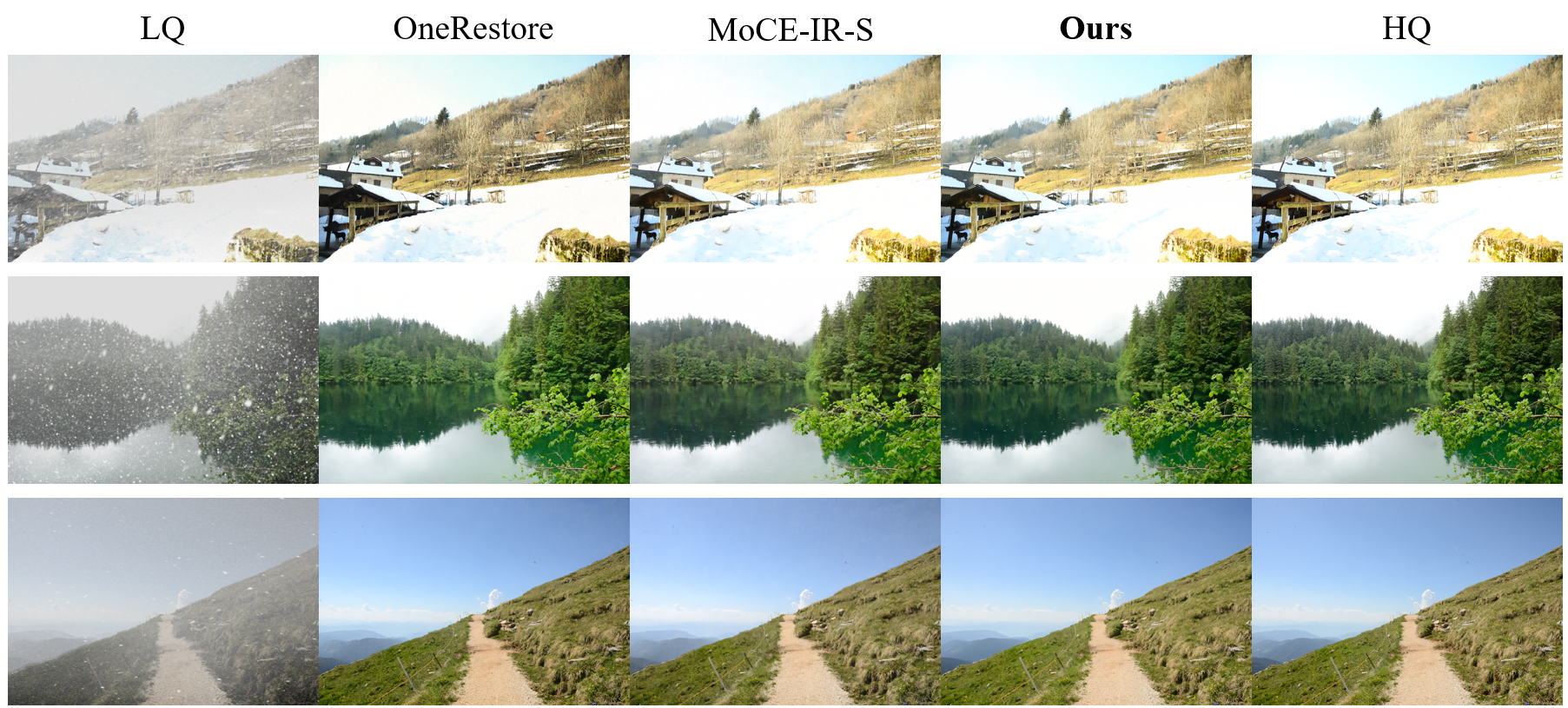}
    \caption{Qualitative comparisons under low-light, haze, and snow degradation on CDD-11.}
    \label{fig:cdd11_low_haze_snow}
\end{figure}

\begin{figure}[H]
    \centering
    \includegraphics[width=\linewidth,height=0.25\textheight,keepaspectratio]{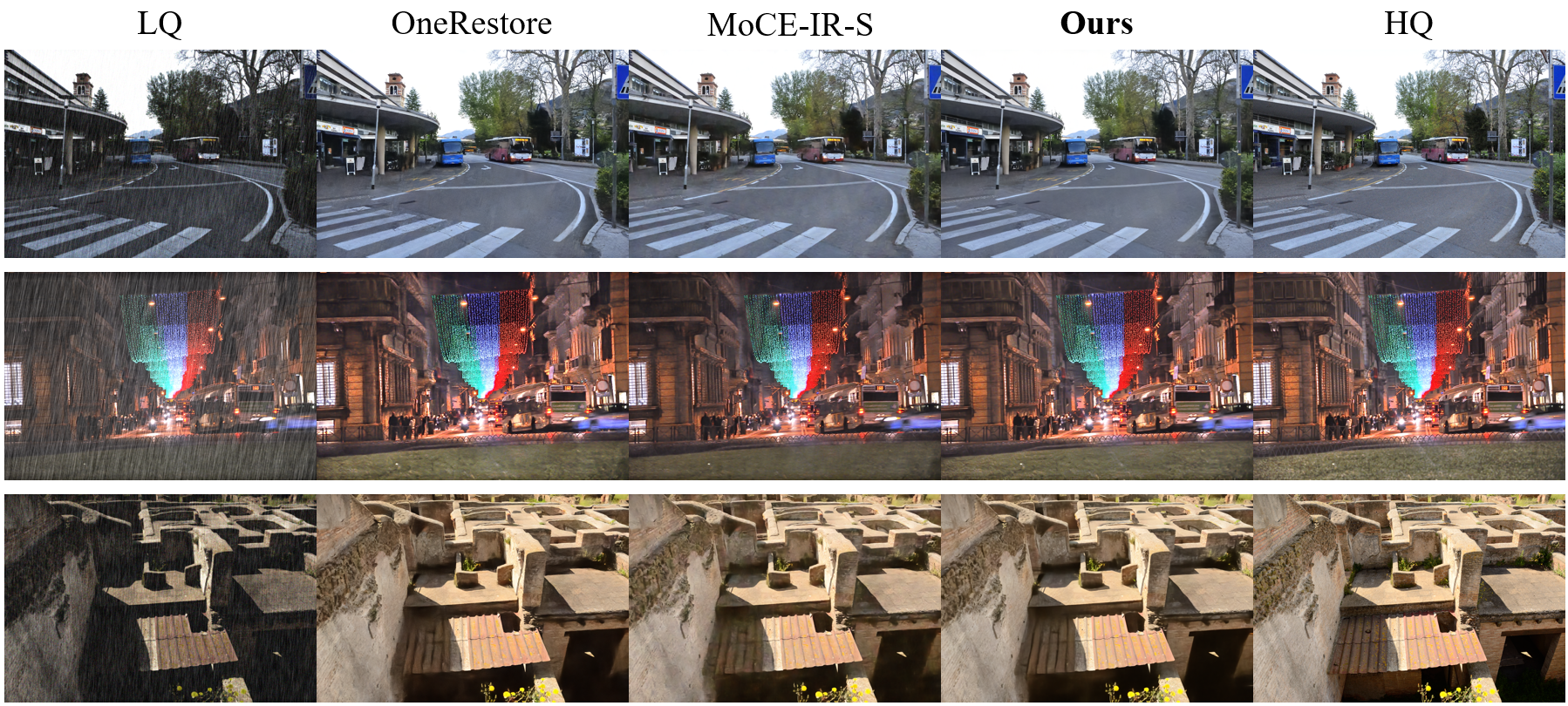}
    \caption{Qualitative comparisons under low-light and rain degradation on CDD-11.}
    \label{fig:cdd11_low_rain}
\end{figure}

\begin{figure}[H]
    \centering
    \includegraphics[width=\linewidth,height=0.25\textheight,keepaspectratio]{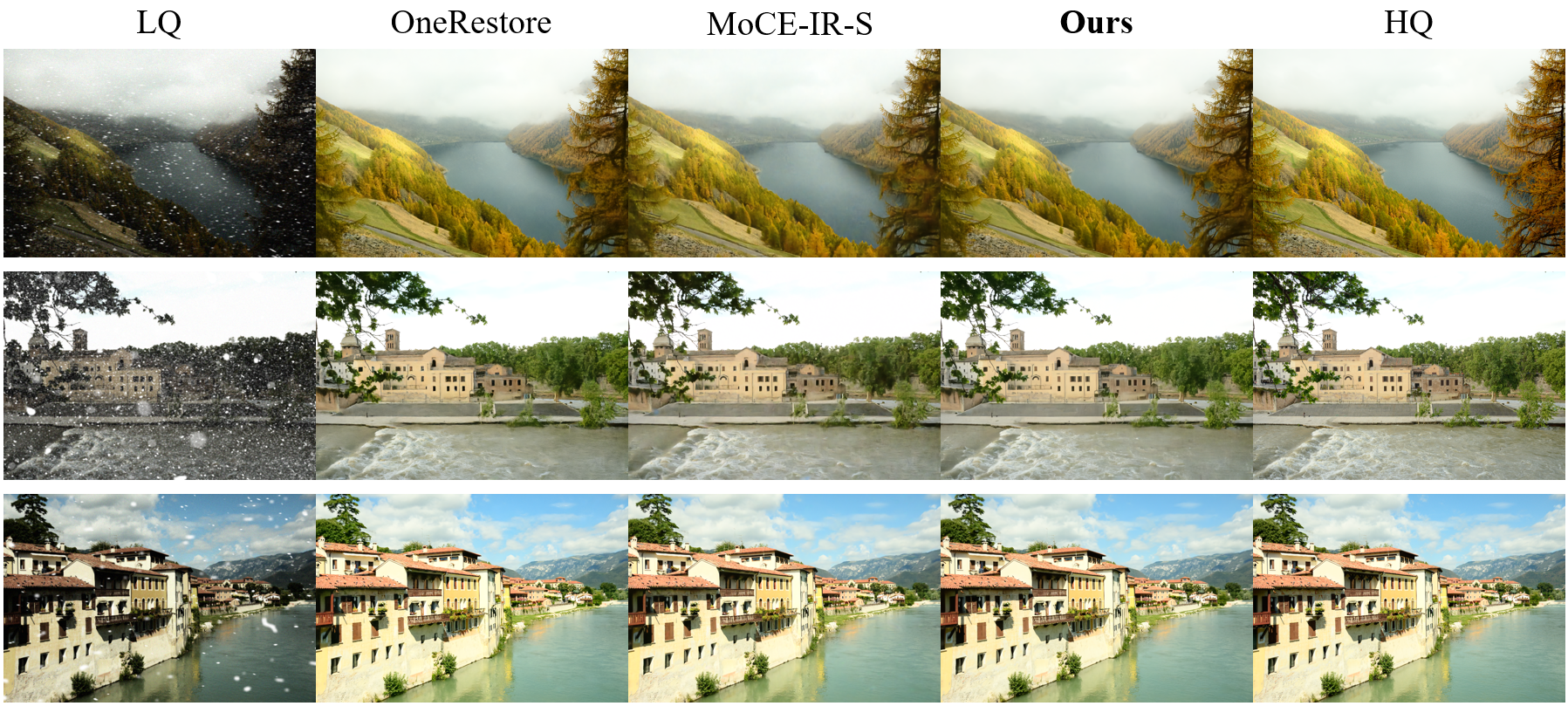}
    \caption{Qualitative comparisons under low-light and snow degradation on CDD-11.}
    \label{fig:cdd11_low_snow}
\end{figure}

We present additional qualitative results on CDD-11
under seven combinations of degradations, including
haze and rain in Fig.~\ref{fig:cdd11_haze_rain},
haze and snow in Fig.~\ref{fig:cdd11_haze_snow},
low-light and haze in Fig.~\ref{fig:cdd11_low_haze},
low-light and rain in Fig.~\ref{fig:cdd11_low_rain},
low-light and snow in Fig.~\ref{fig:cdd11_low_snow},
low-light with haze and rain in Fig.~\ref{fig:cdd11_low_haze_rain},
and low-light with haze and snow in Fig.~\ref{fig:cdd11_low_haze_snow}.
These results illustrate the restoration performance of our method
across diverse scenes and degradation combinations.

\subsection{Visual Results on Multi-Single-Degradation Restoration}
\label{app:qualitative_five}

\begin{figure}[H]
    \centering
    \includegraphics[width=\linewidth,height=0.25\textheight,keepaspectratio]{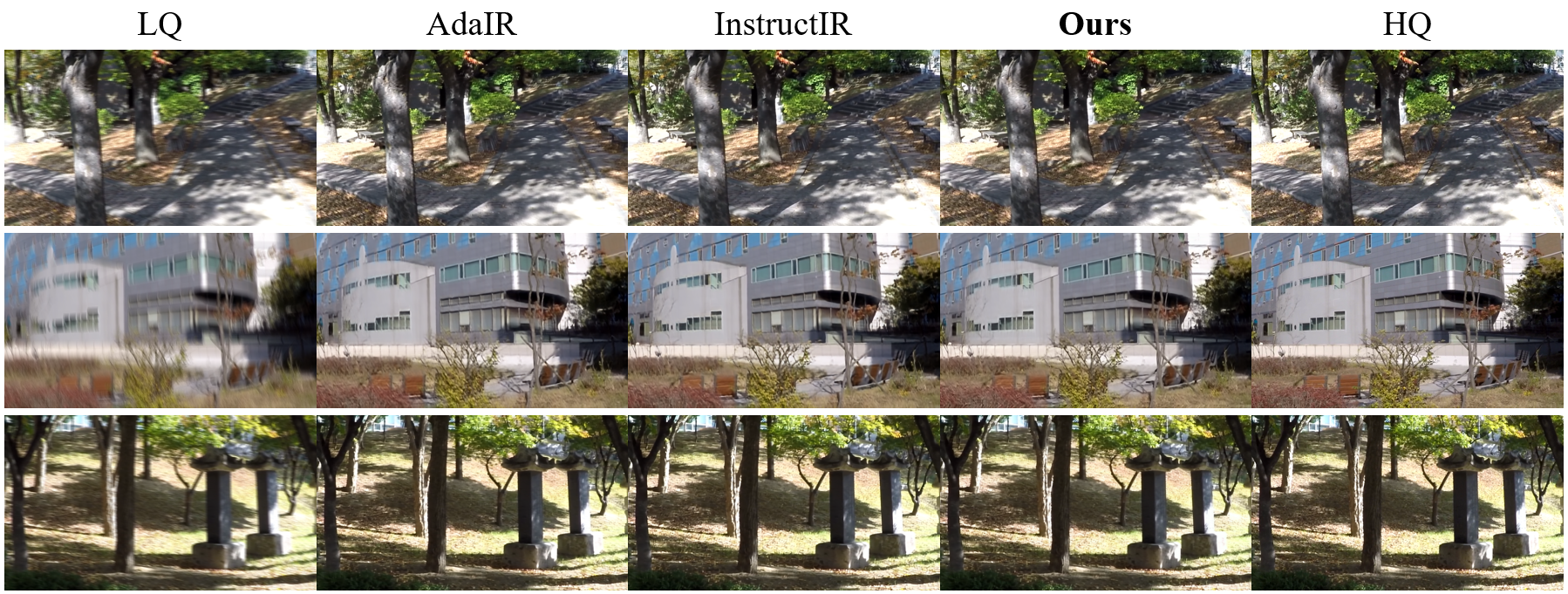}
    \caption{Qualitative comparisons on image deblurring.}
    \label{fig:aio5_deblur}
\end{figure}

\begin{figure}[H]
    \centering
    \includegraphics[width=\linewidth,height=0.25\textheight,keepaspectratio]{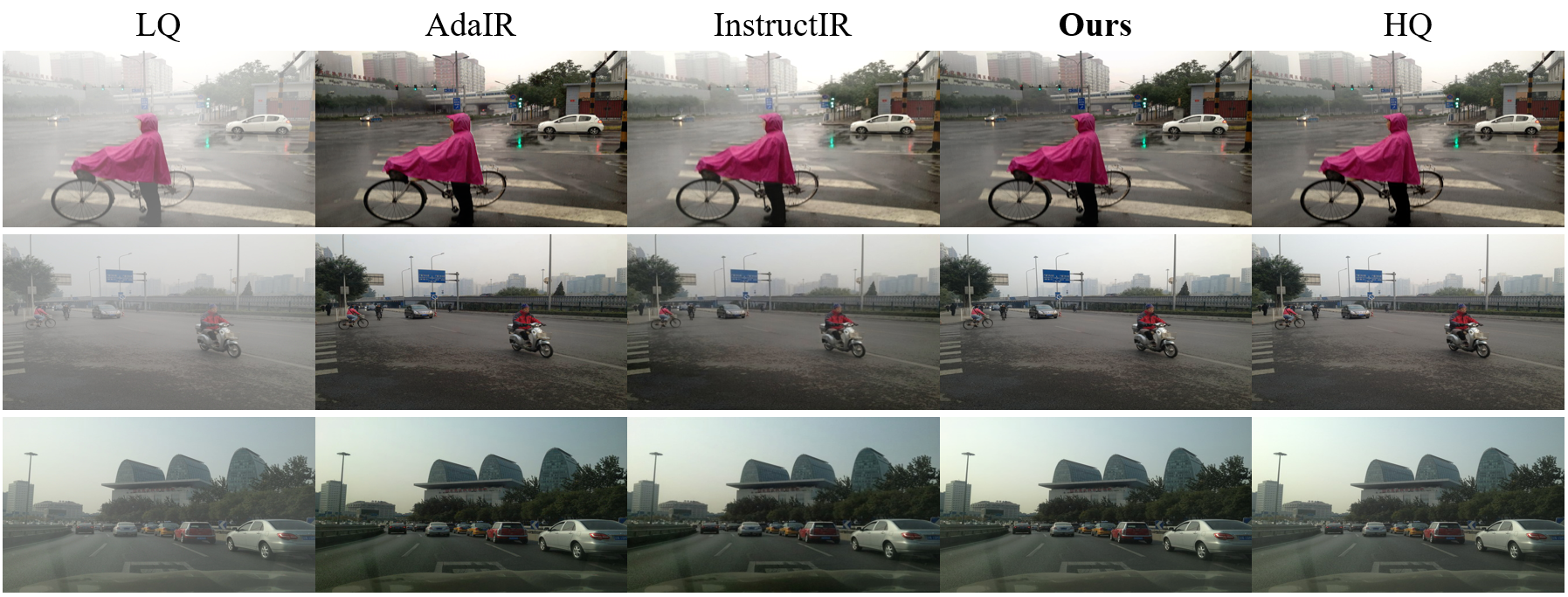}
    \caption{Qualitative comparisons on image dehazing.}
    \label{fig:aio5_dehaze}
\end{figure}

\begin{figure}[H]
    \centering
    \includegraphics[width=\linewidth,height=0.25\textheight,keepaspectratio]{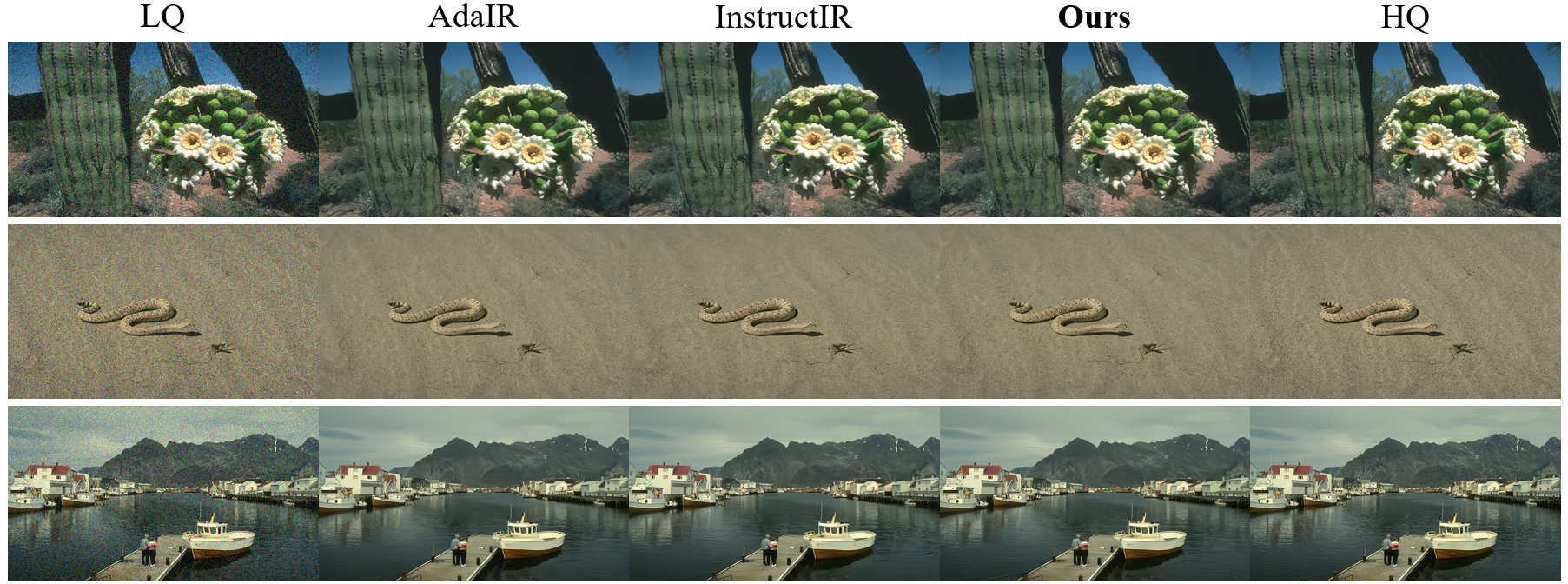}
    \caption{Qualitative comparisons on image denoising.}
    \label{fig:aio5_denoise}
\end{figure}

\begin{figure}[H]
    \centering
    \includegraphics[width=\linewidth,height=0.25\textheight,keepaspectratio]{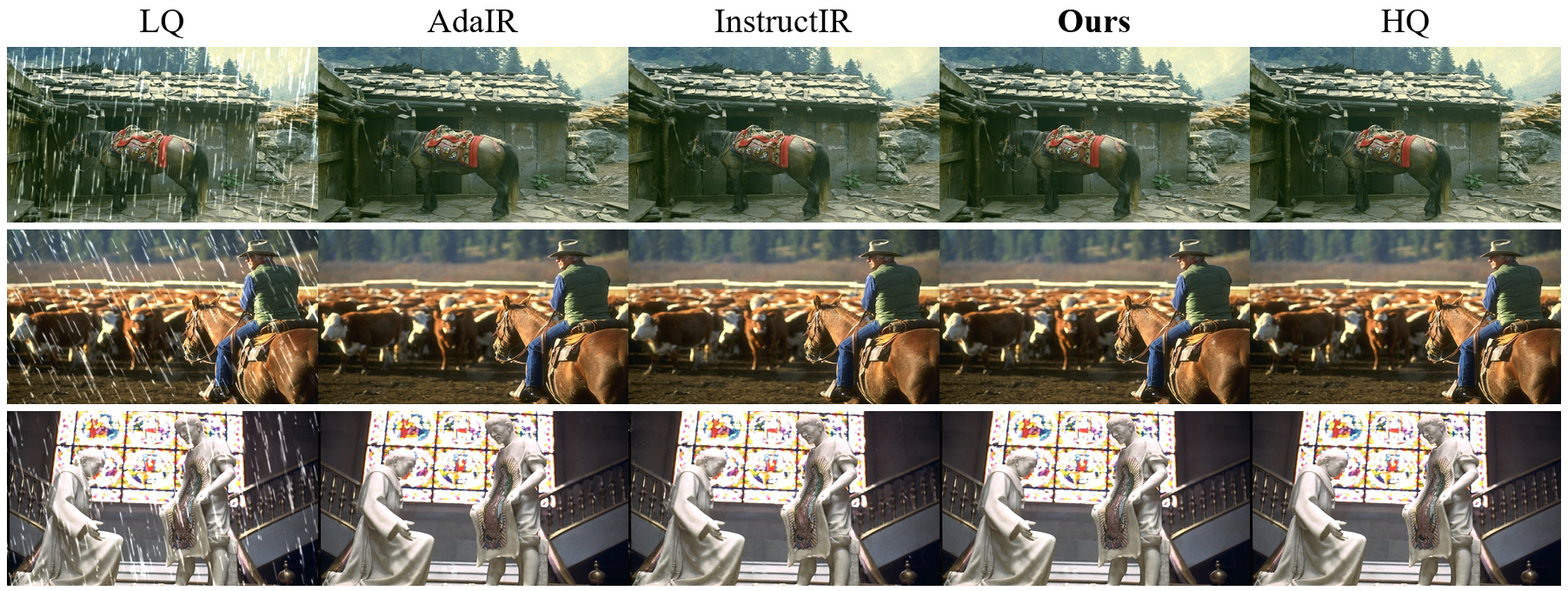}
    \caption{Qualitative comparisons on image deraining.}
    \label{fig:aio5_derain}
\end{figure}

\begin{figure}[H]
    \centering
    \includegraphics[width=\linewidth,height=0.25\textheight,keepaspectratio]{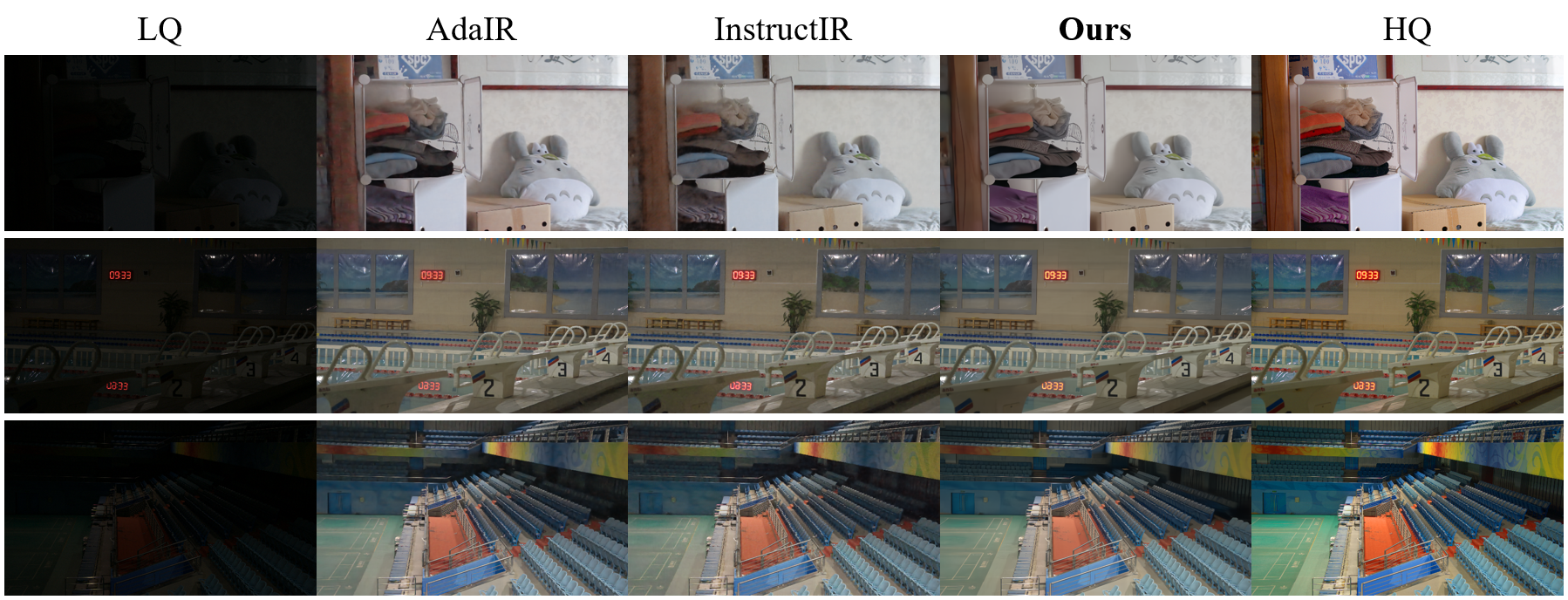}
    \caption{Qualitative comparisons on low-light image enhancement.}
    \label{fig:aio5_lowlight}
\end{figure}

We present additional qualitative results in the
multi-single-degradation setting, including
deblurring in Fig.~\ref{fig:aio5_deblur},
dehazing in Fig.~\ref{fig:aio5_dehaze},
denoising in Fig.~\ref{fig:aio5_denoise},
deraining in Fig.~\ref{fig:aio5_derain},
and low-light enhancement in Fig.~\ref{fig:aio5_lowlight}.
These results illustrate the restoration performance of our method
across diverse scenes and degradation types.

\subsection{Visual Results on Real Foggy Images}
\label{app:qualitative_real}

\begin{figure}[H]
    \centering
    \includegraphics[width=\linewidth,height=0.9\textheight,keepaspectratio]{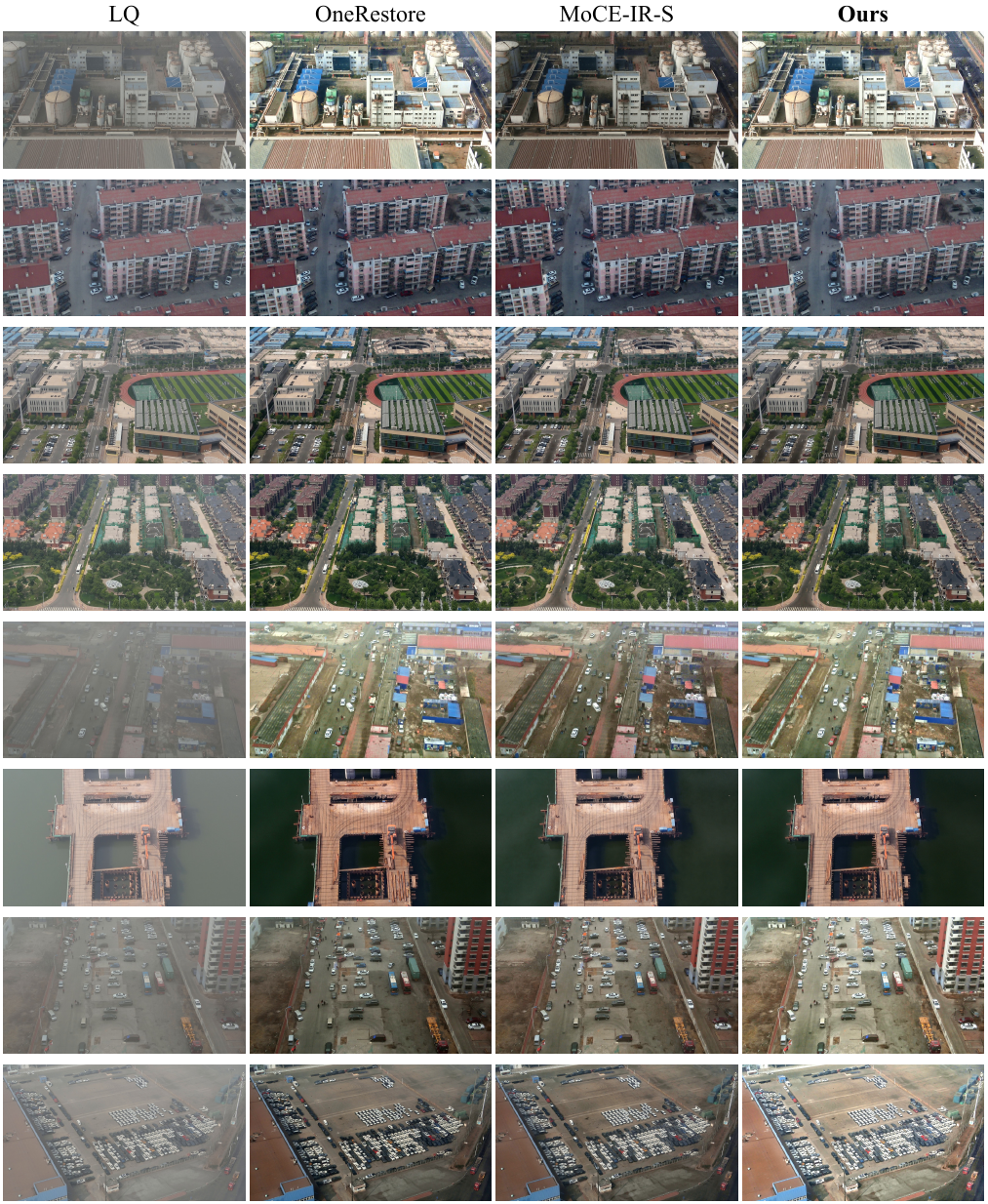}
    \caption{Qualitative comparisons on UAV images captured in real foggy scenes.}
    \label{fig:real_uav}
\end{figure}

We present qualitative restoration results on frames
captured by UAVs in real foggy scenes in Fig.~\ref{fig:real_uav}. We apply \textsc{DFLoRA}
trained on CDD-11 to all frames without additional fine-tuning.
These results illustrate the generalization of our method from
synthetic training data to diverse real foggy scenes.

\clearpage

\end{document}